%% file: main.tex
\documentclass{article} %
\usepackage{arxiv_preprint,times}

\input{math_commands.tex}

\usepackage{hyperref}
\usepackage{url}
\usepackage{booktabs}
\usepackage{graphicx}
\usepackage{wrapfig}
\usepackage{caption}
\usepackage{xspace}
\usepackage{enumitem}
\usepackage{capt-of}
\usepackage{booktabs}
\usepackage{multirow}
\usepackage{graphicx}
\usepackage{titletoc}
\usepackage[table]{xcolor}

\newcommand{\method}{vNeuro\xspace}

\title{vNeuro: Foundation for EEG Vision Models}

\newcommand{\aff}[1]{\textsuperscript{\normalfont#1}}
\author{%
\parbox[t]{\dimexpr\textwidth-2\tabcolsep\relax}{\centering\normalfont
{\large
Zihang Wang\aff{$*$,$\|$}, Kaixin Deng\aff{$\dagger$}, Jathurshan Pradeepkumar\aff{$\ddagger$}, Haohui Jia\aff{$\dagger$},\\
Youhua Shi\aff{$*$}, Peng Chen\aff{\S}, Takashi Matsubara\aff{$\dagger$}, Mohamed Wahib\aff{\S},\\
Yasuko Matsubara\aff{\P}, Yasushi Sakurai\aff{\P}, Xu Cao\aff{$\ddagger$,$\|$} and Zheng Chen\aff{\P,$\|$}\endgraf}
\vspace{4pt}
\aff{$*$}Waseda University, Tokyo, Japan\\
\aff{$\dagger$}Hokkaido University, Sapporo, Japan\\
\aff{$\ddagger$}University of Illinois Urbana-Champaign, Urbana, IL, USA\\
\aff{\S}RIKEN Center for Computational Science, Tokyo, Japan\\
\aff{\P}SANKEN, The University of Osaka, Osaka, Japan\\
\aff{$\|$}NemX Labs\\
Corresponding author: Zheng Chen (chenz@sanken.osaka-u.ac.jp)}
}

\begin{document}

\maketitle

\begin{abstract}
EEG foundation models are typically pretrained from scratch on large corpora of neural recordings. Yet experienced clinical neurophysiologists interpret EEG largely by visual inspection, recognizing spikes, rhythmic bursts, and time–frequency patterns by eye. This raises the question of whether representations learned from natural visual data can be reused for EEG. We introduce vNeuro, a framework that adapts a frozen, video-pretrained V-JEPA 2.1 encoder to EEG through a lightweight trainable interface. vNeuro converts multichannel time–frequency representations into visual tokens that preserve electrode geometry, and trains this interface on unlabeled EEG through latent forecasting with distribution regularization, while the visual backbone remains fixed. During downstream training, only the adapter and classification head are optimized. With a ViT-B backbone, vNeuro achieves balanced accuracies of 81.40\% on TUAB abnormality detection and 68.35\% on TUEV event classification (68.73\% with ViT-G), competitive with EEG foundation models pretrained on tens of thousands of hours of EEG. Ablation and representation analyses show that both the EEG-to-visual token mapping and the regularized self-supervised adaptation contribute to performance. These results suggest that pretrained visual encoders can serve as effective EEG backbones without pretraining a large EEG-specific model.
\end{abstract}

\input{sections/Introduction}

\input{sections/Related_Works}

\input{sections/Methodology}

\input{sections/Experiments}

\input{sections/Conclusion}

\input{sections/AI_statement}

\bibliography{references}
\bibliographystyle{preprint}

\appendix

\input{appendix/appendix}

\end{document}

%% file: math_commands.tex
\usepackage{amsmath,amsfonts,bm}

\def\eqref#1{equation~\ref{#1}}

\def\1{\bm{1}}

\DeclareMathAlphabet{\mathsfit}{\encodingdefault}{\sfdefault}{m}{sl}
\SetMathAlphabet{\mathsfit}{bold}{\encodingdefault}{\sfdefault}{bx}{n}

%% file: sections/Introduction.tex
\section{Introduction}
\label{sec:introduction}

Foundation models are reshaping electroencephalogram (EEG) analysis \citep{pradeepkumar2026tokenizing}. 
Rather than training a separate network for each task, recent models pretrain a general-purpose encoder on large, heterogeneous corpora and adapt it to downstream tasks ranging from abnormality detection to event classification \citep{LaBraM,CBraMod,REVE}. 
These models follow what we call a ``signal-native" paradigm: the tokenizer and the encoder are learned from EEG alone, so the model must acquire generic local structure, such as transients, oscillations, and time–frequency textures, from the same data. 
As a result, progress has been driven largely by scaling EEG pretraining, with corpora growing to tens of thousands of hours \citep{ma2026codebrain}. 
Yet EEG remains limited in volume, noisy, and heterogeneous across devices and montages compared with the image and video collections behind modern visual encoders, and expert annotation is costly. 
We therefore ask: \emph{must an EEG encoder learn local signal structure from a signal perspective?}

Clinical practice suggests that it need not. 
Doctors interpret EEGs through \textbf{visual inspection}, identifying spikes, rhythmic bursts, and broadband transients and tracking their evolution across electrodes and time \citep{kotoge2025dynamic}.
For continuous recordings, quantitative time–frequency displays further compress hours of activity into visible patterns of frequency, power, and rhythmicity \citep{chenIJCAI}. 
This practice does not imply that EEG is an image; rather, it points to a shared computational structure: local patterns acquire meaning through their multiscale context. 
Seen this way, the ``signal-native" paradigm learns both EEG-specific patterns and how to organize them into contextual representations from EEG alone. 
This makes even general structural learning dependent on the scale and diversity of EEG corpora.
Visual encoders pretrained on large images have already learned such organization, and visual pretraining has been shown to transfer to one-dimensional time series \citep{VisionTS}. 
This suggests that a visual encoder serves as a structural prior, while only the EEG-specific interface and temporal dynamics are learned from EEGs.

In this paper, we ask: \emph{can a vision model become an EEG modeling foundation?} 
We call this class of models \emph{EEG vision models}, which learn EEG through visual encoders rather than from EEG alone. 
We realized this is non-trivial and raises three challenges.
\textbf{1) What should a visual encoder see?} EEG has no natural visual form. Its informative structure lies in time-frequency patterns and their organization across electrodes, and an interface must present this structure as the kind of local structure a visual encoder can organize.
A poor interface hides this structure, however strong the encoder. 
\textbf{2) What must be learned from EEG?} A visual encoder brings general machinery for organizing local patterns, but no prior knowledge of how EEG activity evolves across windows. This EEG-specific knowledge must be acquired from the recordings themselves and, because labels are scarce, without relying on annotations. 
\textbf{3) How can adaptation remain informative?} When learning is confined to a small EEG-specific part of the model, it can find shortcuts that satisfy the training objective while discarding what distinguishes one recording from another. Adaptation must therefore keep representations diverse and informative, not merely predictable.

\begin{figure}[t]
    \centering
    \includegraphics[width=0.9\linewidth]{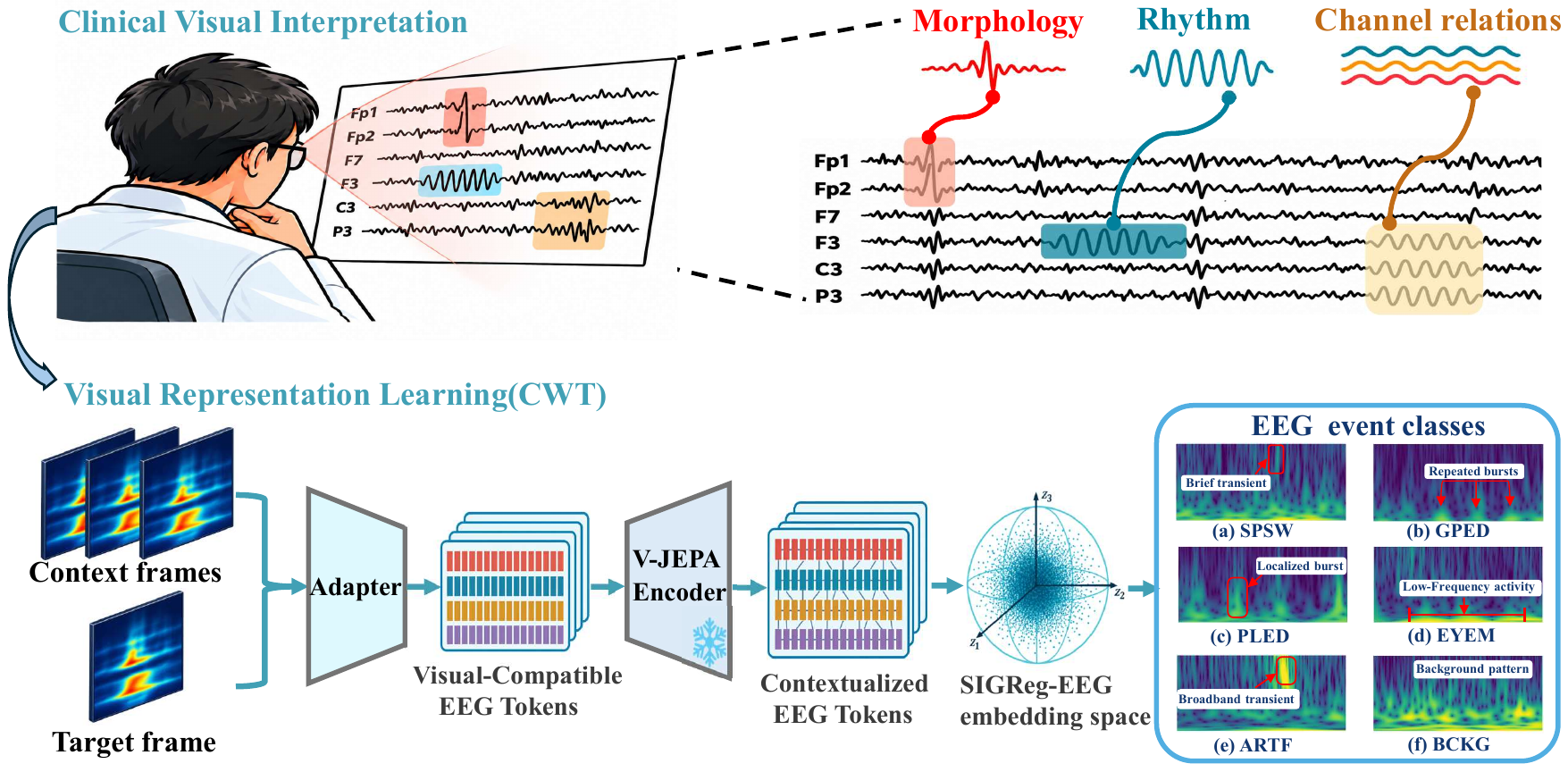}
    \caption{
    \textbf{Clinical motivation and conceptual overview of vNeuro.}
    \textbf{Top:} Clinical EEG interpretation integrates waveform morphology, rhythmic activity, and inter-channel relationships. \textbf{Bottom:} vNeuro converts multichannel EEG into continuous wavelet transform (CWT) frames, maps them to visual-compatible tokens through a trainable adapter, and processes them with a frozen, video-pretrained V-JEPA 2.1 encoder. Self-supervised adaptation performs latent forecasting from context to target frames, while SIGReg regularizes the EEG embedding space. The resulting representations support downstream event classification. The right panel shows representative CWT patterns from the six TUEV event classes; highlighted regions illustrate characteristic time--frequency patterns rather than model attribution.}
    \label{fig:veeg_overview}
    \vspace{-2mm}
\end{figure}

In this paper, we therefore propose \method, an EEG foundation model that opens a new paradigm of EEG vision models. 
Rather than pretraining an EEG encoder, we keep a pretrained visual encoder frozen and learn only what is specific to EEG, answering the three questions above through three designs.
\textbf{1) EEG-to-vision tokenizer.} The adapter transforms multichannel wavelet representations into local time--frequency tokens on the encoder's native grid and injects bipolar electrode geometry through topology-conditioned gating.
\textbf{2) Latent temporal forecasting.} A position-conditioned predictor trains the interface without labels by forecasting the latent state of a future window from preceding windows, capturing cross-window dynamics without reconstructing raw signals.
\textbf{3) Representation geometry.} A distribution regularizer encourages the distributions of randomly projected EEG states to match a standard Gaussian reference across samples at each frame position, discouraging representation collapse during latent forecasting.
Overall, our contributions are as follows:

\begin{itemize}[left=0pt]
\vspace{-0.1in}
\item \textbf{Formulating New EEG Foundation Modeling.}
We first frame this problem as how to repurpose a visual encoder as a structural prior for EEG, so that only the EEG-specific interface and temporal dynamics are learned from recordings. This leads to a new \emph{EEG vision models} paradigm.
\item \textbf{Proposing novel \method.}
To our knowledge, \method is the first EEG vision model. It keeps a video-pretrained V-JEPA~2.1 encoder frozen and trains only a lightweight EEG-to-vision tokenizer through label-free latent temporal forecasting, with SIGReg preventing representation collapse.
\item \textbf{Broad Evaluation and Analysis.}
We compare 17 signal-processing representations of EEG as inputs to visual encoders.
In experiments on TUEV and TUAB,
\method achieves balanced accuracies of 68.73\% on TUEV and 81.40\% on TUAB, improvements of 11.77 and 1.30 percentage points over the strongest baselines, respectively. 

\end{itemize}

%% file: sections/Related_Works.tex
\section{Related Work}
\label{sec:related_work}

\noindent \textbf{EEG Foundation Models.}
EEG foundation models aim to learn representations that transfer across tasks and recording configurations. Early decoding architectures established useful inductive biases: EEGNet uses compact temporal and spatial convolutions~\citep{EEGNet}, while EEGConformer augments convolutional features with self-attention~\citep{EEGConformer}. More recent models extend representation learning to unlabeled and heterogeneous recordings. BENDR introduces masked contrastive prediction~\citep{BENDR}; BIOT supports varying channel sets and recording lengths through channel-wise spectral tokens and channel--temporal embeddings~\citep{BIOT}; tokenization-based approaches include TFM-Tokenizer, which learns a discrete vocabulary of single-channel time--frequency motifs~\citep{pradeepkumar2026tokenizing}; and REVE addresses acquisition variability using electrode--time position encoding and large-scale masked autoencoding~\citep{REVE}. Their pretraining objectives range from predicting discrete spectral codes in LaBraM~\citep{LaBraM} and reconstructing masked waveforms in CBraMod~\citep{CBraMod}, to jointly aligning and reconstructing signals in EEGPT~\citep{EEGPT} and predicting contextual latent targets in EEG-JEPA~\citep{EEG-JEPA}. While these approaches derive their representation backbones from biosignal recordings, we investigate visual pretraining as a complementary source of representations for EEG decoding.

\noindent \textbf{Visual Priors for Time Series and Signals.}
VisionTS renders time series as images and uses an ImageNet-pretrained masked autoencoder for zero-shot forecasting~\citep{VisionTS}, showing that visual pretraining can transfer to temporal signals. For EEG, this raises the question of how to present electrode relationships and time--frequency structure at the encoder's input. JEPA-style models learn visual representations by predicting the latent embeddings of masked image and video regions~\citep{I-JEPA,V-JEPA}, and V-JEPA~2.1 extends this to dense spatiotemporal features~\citep{vjepa21}. EEG-VJEPA applies the V-JEPA framework to EEG, learning the encoder from EEG recordings~\citep{EEG-VJEPA}. vNeuro instead transfers the pretrained visual weights: it keeps V-JEPA~2.1 frozen and learns only an EEG-to-token adapter that encodes time--frequency structure and electrode geometry.

%% file: sections/Methodology.tex
\section{Methodology}
\label{sec:method}

\subsection{Framework}
\label{sec:framework}

We propose vNeuro, which adapts a frozen, video-pretrained
V-JEPA~2.1~\citep{vjepa21} encoder to EEG classification
through token adaptation and regularized latent forecasting.

\begin{figure}[t]
    \centering
    \includegraphics[width=\linewidth]{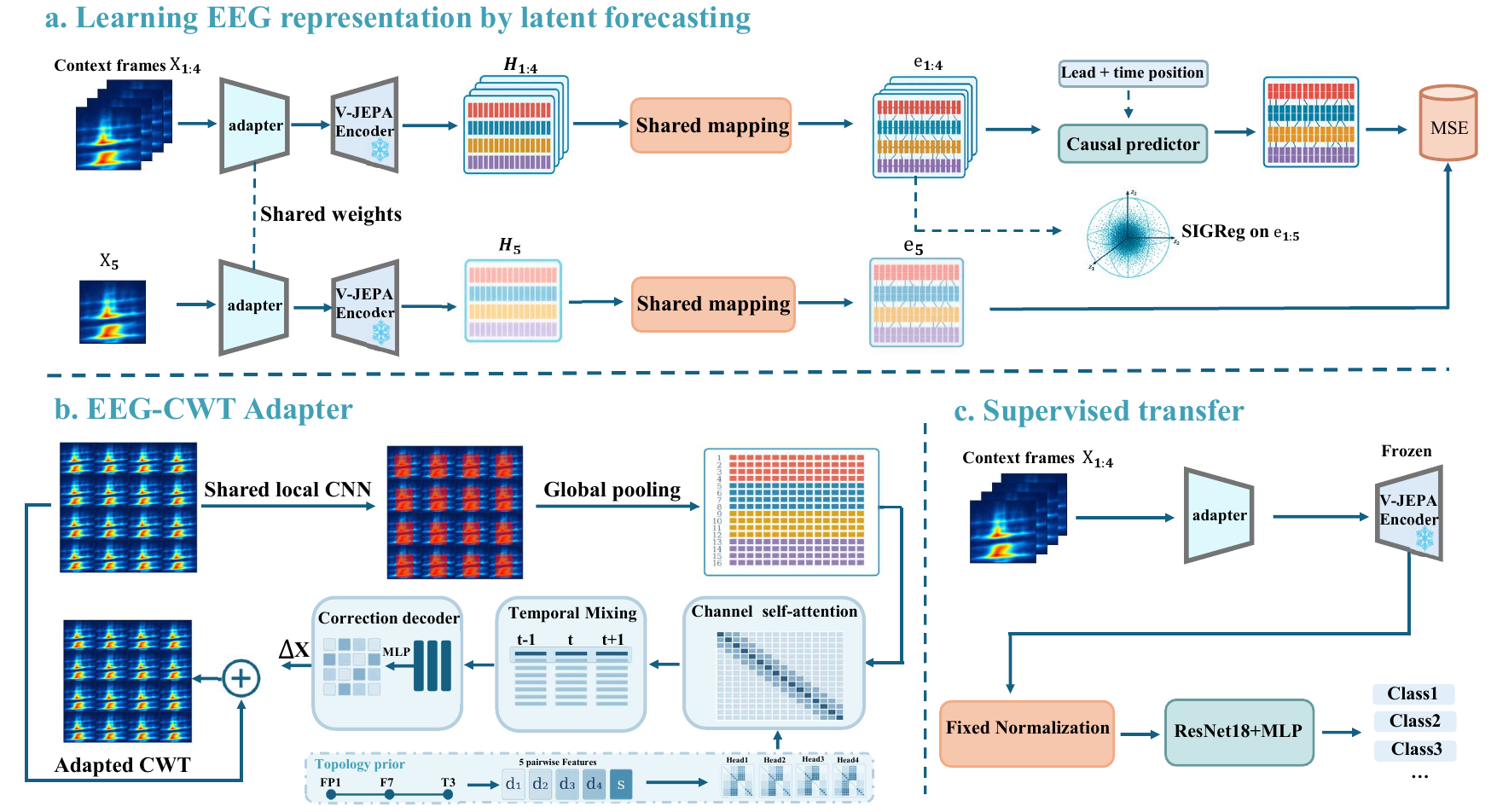}
    \caption{
    \textbf{Overview of vNeuro.}
    \textbf{a,} Context and target clips are encoded separately
    through a shared adapter and frozen V-JEPA~2.1 encoder.
    A position-conditioned predictor forecasts the target state
    with MSE supervision, while SIGReg regularizes both context
    and target states.
    \textbf{b,} The EEG-CWT adapter combines local time--frequency
    encoding, topology-conditioned gating and temporal mixing
    to produce visual-compatible tokens.
    \textbf{c,} Supervised transfer applies fixed training-set
    normalization and a ResNet18--MLP classification head
    to the context token grids.
    }
    \label{fig:veeg_framework}
    \vspace{-1mm}
\end{figure}

\begin{itemize}[left = 0pt]
    \item \textbf{EEG-to-Visual Token Adaptation.}
    The EEG-CWT-Adapter converts multichannel wavelet representations into tokens compatible with the visual Transformer. 
    It combines local time--frequency encoding, topology-conditioned token gating, and temporal mixing, then projects the resulting embeddings to the backbone width.

    \item \textbf{Frozen Visual Encoding and Latent Forecasting.}
    The frozen encoder processes the adapted tokens to obtain contextualized EEG representations. We encode a four-frame context and its target frame, pool the tokens within each frame, and project them into normalized states. A position-conditioned Transformer predictor uses the context states to forecast the target state.

    \item \textbf{Forecasting and Distribution-Regularized Learning.}
    We jointly optimize the adapter and auxiliary projection, position-encoding, and prediction modules using future-state mean-squared error and
    SIGReg~\citep{LeJEPA}. The forecasting term encourages the states to retain information predictive
    of subsequent EEG activity, while SIGReg constrains the distributions of encoded states across samples at each frame position.
\end{itemize}

\subsection{EEG-to-Visual Token Adaptation}
\label{sec:token_adaptation}

EEG differs from video in both channel semantics and spatial organization: its channels are bipolar derivations, whereas its local structure is expressed
over time and frequency. The EEG-CWT-Adapter therefore constructs the visual token interface through three operations. Given five frames of per-lead
continuous wavelet transform (CWT) maps, we first separate the four-frame context from the fifth-frame target so that all subsequent temporal operations
remain within the supplied clip.

\paragraph{Local time--frequency tokens.}
A shared CNN processes each frame with the 16 bipolar leads as input channels. Its initial $1\times1$ convolution mixes lead values at each time--frequency
location, and subsequent convolutions extract local patterns while reducing the map to $L_t\in\mathbb{R}^{64\times128}$ on a $4\times16$ grid. Grid rows index frequency and columns index within-frame time, so each token represents a local time--frequency region after joint lead processing rather than an
individual electrode. The same CNN is applied to every context and target frame, placing all frames in a common token coordinate system before temporal mixing and visual encoding.

\paragraph{Topology-conditioned token gating.}
Channel mixing removes an explicit lead axis from $L_t$. 
A parallel branch retains this structure by pooling each lead map to $4\times8$ and mapping it to a 64-dimensional descriptor. For bipolar leads $i$ and $j$, geometry-aware
self-attention adds the head-specific bias:
\begin{equation}
    b_{ij}^{(h)}=(w^{(h)})^\top
    [d_{ij}^{++},d_{ij}^{+-},d_{ij}^{-+},d_{ij}^{--},s_{ij}]^\top,
    \label{eq:topology_bias_main}
\end{equation}
where the four distances connect their ordered positive and negative electrode endpoints, and $s_{ij}$ indicates whether distinct leads share an electrode. The ordered distances distinguish bipolar derivations that a single
lead midpoint cannot, while $s_{ij}$ explicitly marks intersecting derivations. Local tokens then query the updated lead descriptors through cross-attention to generate gate features $G_t$:
\begin{equation}
    \widetilde L_t=L_t\odot(1+0.1\tanh G_t).
    \label{eq:token_gate}
\end{equation}
Geometry therefore leads self-attention before cross-attention transfers it to the time--frequency grid. This two-step interaction conditions local
signal features without assigning one visual token to each electrode. The final gate projection is initialized to zero, giving an identity mapping at the start of
training, while the bounded multiplicative factor restricts feature scaling
to $[0.9,1.1]$.

\paragraph{Temporal mixing and visual interface.}
At each grid position, a residual depthwise temporal convolution with kernel size three mixes neighboring frames independently within each feature
channel. 
Depthwise mixing preserves the identity of each grid position and separates temporal aggregation from feature mixing. Because context and target are separated before adaptation, this operation cannot cross their boundary. Layer normalization and a linear
projection then match the backbone width $E$. The resulting adapter $A_\phi$ supplies a $(T',4,16)$ token grid, where $T'=4$ for context and $T'=1$ for
target, preserving the time--frequency layout while exposing a visual temporal token sequence to the frozen backbone. 
Appendix~\ref{app:adapter}
gives the layer specifications and complete attention operations.

\subsection{Frozen Visual Encoding and Latent Forecasting}
\label{sec:latent_forecasting}

The shared adapter and frozen visual Transformer $F_\Theta$ encode context and target separately, bypassing native video patch embedding. The four
context frames interact jointly within the backbone. For each output grid $H_t\in\mathbb{R}^{64\times E}$, a shared projector $\mathcal P_\eta$ maps the mean token feature to $s_t\in\mathbb{R}^{d}$. Spherical
normalization and a position-conditioned predictor then define:
\begin{equation}
    e_t=\sqrt d\,\frac{s_t}{\|s_t\|_2},
    \qquad \widehat e_5=\mathcal Q_\rho\!\left(
    [\mathcal T_\psi(e_{1:4}+\tau_{1:4};p_{1:4})]_4\right).
    \label{eq:state_forecast}
\end{equation}
Here, we set $d$ to 192 dimensions and $\tau_t$ is a learned temporal embedding, and $p_t$ encodes lead midpoints and frame order. The LeWorldModel-based causal predictor \citep{LeWM} uses the final context output to forecast the target state;
the prediction projector $\mathcal Q_\rho$ leaves its output unnormalized. The predictor's causal mask acts
on states already informed by all four context frames. Encoding and conditioning details appear in Appendices~\ref{app:encoding} and~\ref{app:predictor}.

\definecolor{ResultGray}{HTML}{595959}
\definecolor{OursBlue}{HTML}{294E6B}
\definecolor{BestOrange}{HTML}{FAD7C3}
\definecolor{BaseBlue}{HTML}{D9DEF2}
\definecolor{BestOrangeText}{HTML}{E8853F}  
\definecolor{BaseBlueText}{HTML}{7B8ED8}

\subsection{Forecasting and Distribution-Regularized Learning}
\label{sec:learning_objectives}

\textbf{Self-supervised adaptation.}
Future-state prediction encourages temporal information retention, but constant states can minimize prediction error even with fixed norms. We therefore combine forecasting with SIGReg~\citep{LeJEPA}:
\begin{equation}
    \mathcal L_{\mathrm{Stage1}}
    =\underbrace{\frac{1}{Nd}\sum_{n=1}^{N}
    \|\widehat e_{n,5}-e_{n,5}\|_2^2}_{\mathcal L_{\mathrm{pred}}}
    +0.09\,\mathcal L_{\mathrm{SIG}}.
    \label{eq:joint_objective}
\end{equation}
SIGReg compares random one-dimensional projections of $e_{1:5}$ with a Gaussian reference, separately at each frame position across the $N$ samples in a local microbatch. It regularizes encoded states,
including the target; the states remain on a fixed-radius sphere. Forecasts receive the prediction loss. Both branches backpropagate through the shared adapter and projector, without a stop-gradient or momentum target encoder. We jointly train the adapter, projectors, position encoder, and predictor while keeping $\Theta$ fixed. Appendix~\ref{app:sigreg} gives the full regularizer.

\textbf{Supervised classification.}
\label{sec:supervised_adaptation}
Stage~2 retains the adapter and frozen backbone, discarding the auxiliary forecasting modules. 
The first four frames' full token grids undergo fixed training-set normalization, shared per-frame ResNet18 readout, and concatenation for MLP classification. 
Class-weighted, label-smoothed cross-entropy updates the adapter and classification head
(Appendix~\ref{app:classification}).

%% file: sections/Experiments.tex
\begin{table*}[t]
\centering
\caption{
Performance on TUAB and TUEV (mean $\pm$ standard deviation).
Higher is better for all metrics.
The best result in each column is bold and highlighted in
\textcolor{BestOrangeText}{orange};
the best baseline within each category is highlighted in
\textcolor{BaseBlueText}{blue}.
}
\label{tab:main_results}

\begingroup
\fontsize{8}{9.6}\selectfont
\setlength{\tabcolsep}{1.6pt}
\setlength{\arrayrulewidth}{0.3pt}
\renewcommand{\arraystretch}{1.65}
\setlength{\aboverulesep}{2.5pt}
\setlength{\belowrulesep}{2.5pt}

\newcommand{\tblresult}[2]{%
  \mbox{$#1$\,%
  {\color{ResultGray}\fontsize{6.2}{7.3}\selectfont$\pm #2$}}%
}
\newcommand{\tblbest}[2]{%
  \cellcolor{BestOrange}%
  \mbox{$\mathbf{#1}$\,%
  {\color{ResultGray}\fontsize{6.2}{7.3}\selectfont$\pm #2$}}%
}
\newcommand{\tblbase}[2]{%
  \cellcolor{BaseBlue}%
  \mbox{$#1$\,%
  {\color{ResultGray}\fontsize{6.2}{7.3}\selectfont$\pm #2$}}%
}

\resizebox{\textwidth}{!}{%
\begin{tabular}{
  @{}l|lc
  *{3}{c}
  @{\hspace{6pt}}
  *{3}{c}@{}
}
\toprule[0.85pt]

\multirow{2}{*}[-2pt]{\textbf{Category}}
& \multirow{2}{*}[-2pt]{\textbf{Method}}
& \multirow{2}{*}[-2pt]{%
  \fontsize{7.2}{8.3}\selectfont
  \shortstack{\textbf{Learnable}\\\textbf{params.}}}
& \multicolumn{3}{c}{\textbf{TUAB}}
& \multicolumn{3}{c}{\textbf{TUEV}} \\

\cmidrule(lr){4-6}
\cmidrule(lr){7-9}

& & &
\textbf{BA} &
\textbf{AUC-PR} &
\textbf{AUROC} &
\textbf{BA} &
{\fontsize{7.1}{8.3}\selectfont
 \textbf{Cohen's $\kappa$}} &
\textbf{Weighted F1} \\

\midrule[0.45pt]

\multirow{7}{*}{%
  \shortstack[l]{%
    \textit{Task-}\\
    \textit{specific}\\
    \textit{models}}}
& EEGNet & 0.003M
& \tblresult{0.7642}{0.0036}
& \tblresult{0.8299}{0.0043}
& \tblresult{0.8412}{0.0031}
& \tblresult{0.3876}{0.0143}
& \tblresult{0.3577}{0.0155}
& \tblresult{0.6539}{0.0120} \\

& EEGConformer & 0.55M
& \tblresult{0.7758}{0.0049}
& \tblresult{0.8427}{0.0054}
& \tblresult{0.8445}{0.0038}
& \tblresult{0.4074}{0.0164}
& \tblresult{0.3967}{0.0195}
& \tblresult{0.6983}{0.0152} \\

& SPaRCNet & 0.79M
& \tblresult{0.7896}{0.0018}
& \tblresult{0.8414}{0.0018}
& \tblresult{0.8676}{0.0012}
& \tblresult{0.4161}{0.0262}
& \tblbase{0.4233}{0.0181}
& \tblbase{0.7024}{0.0104} \\

& ContraWR & 1.6M
& \tblresult{0.7746}{0.0041}
& \tblresult{0.8421}{0.0104}
& \tblresult{0.8456}{0.0074}
& \tblbase{0.4384}{0.0349}
& \tblresult{0.3912}{0.0237}
& \tblresult{0.6893}{0.0136} \\

& CNN-Transformer & 3.2M
& \tblresult{0.7777}{0.0022}
& \tblresult{0.8433}{0.0039}
& \tblresult{0.8461}{0.0013}
& \tblresult{0.4087}{0.0161}
& \tblresult{0.3815}{0.0134}
& \tblresult{0.6854}{0.0293} \\

& FFCL & 2.4M
& \tblresult{0.7848}{0.0038}
& \tblresult{0.8448}{0.0065}
& \tblresult{0.8569}{0.0051}
& \tblresult{0.3979}{0.0104}
& \tblresult{0.3732}{0.0188}
& \tblresult{0.6783}{0.0120} \\

& ST-Transformer & 3.5M
& \tblbase{0.7966}{0.0023}
& \tblbase{0.8521}{0.0026}
& \tblbase{0.8707}{0.0019}
& \tblresult{0.3984}{0.0228}
& \tblresult{0.3765}{0.0306}
& \tblresult{0.6823}{0.0190} \\

\midrule[0.35pt]

\multirow{5}{*}{%
  \shortstack[l]{%
    \textit{EEG}\\
    \textit{foundation}\\
    \textit{models}}}
& BIOT & 3.2M
& \tblresult{0.7959}{0.0057}
& \tblresult{0.8792}{0.0023}
& \tblbase{0.8815}{0.0043}
& \tblresult{0.5281}{0.0225}
& \tblresult{0.5273}{0.0249}
& \tblresult{0.7492}{0.0082} \\

& LaBraM & 5.8M
& \tblresult{0.7735}{0.0030}
& \tblresult{0.8531}{0.0028}
& \tblresult{0.8557}{0.0027}
& \tblresult{0.5550}{0.0403}
& \tblresult{0.5175}{0.0339}
& \tblresult{0.7450}{0.0194} \\

& CBraMod & 4.0M
& \tblresult{0.5000}{0.0000}
& \tblresult{0.4938}{0.0443}
& \tblresult{0.5281}{0.0409}
& \tblbase{0.5696}{0.0221}
& \tblresult{0.5588}{0.0273}
& \tblresult{0.7702}{0.0137} \\

& WaveBrain & 3.0M
& \tblresult{0.7861}{0.0071}
& \tblresult{0.8827}{0.0071}
& \tblresult{0.8742}{0.0028}
& \tblresult{0.5685}{0.0126}
& \tblbase{0.5690}{0.0298}
& \tblbase{0.7716}{0.0144} \\

& REVE-Base & 12.0M
& \tblbase{0.8010}{0.0050}
& \tblbase{0.8890}{0.0040}
& \tblresult{0.8790}{0.0040}
& \tblresult{0.4540}{0.0160}
& \tblresult{0.5590}{0.0380}
& \tblresult{0.7710}{0.0180} \\

\midrule[0.45pt]

\multirow{3}{*}{\textcolor{OursBlue}{\textit{Ours}}}
& \textcolor{OursBlue}{\textbf{vNeuro-B (ViT-B)}} & 12.64M
& \tblbest{0.8140}{0.0023}
& \tblbest{0.8961}{0.0011}
& \tblbest{0.8926}{0.0025}
& \tblresult{0.6835}{0.0119}
& \tblresult{0.6498}{0.0277}
& \tblresult{0.8110}{0.0135} \\

& \textcolor{OursBlue}{\textbf{vNeuro-L (ViT-L)}} & 12.82M
& \tblresult{0.8062}{0.0026}
& \tblresult{0.8878}{0.0033}
& \tblresult{0.8853}{0.0035}
& \tblresult{0.6743}{0.0121}
& \tblresult{0.6406}{0.0044}
& \tblresult{0.8062}{0.0017} \\

& \textcolor{OursBlue}{\textbf{vNeuro-G (ViT-G)}} & 13.27M
& \tblresult{0.8023}{0.0035}
& \tblresult{0.8724}{0.0073}
& \tblresult{0.8793}{0.0041}
& \tblbest{0.6873}{0.0116}
& \tblbest{0.6995}{0.0126}
& \tblbest{0.8238}{0.0119} \\

\bottomrule[0.85pt]
\end{tabular}%
}

\par\vspace{4pt}
\begin{minipage}{\textwidth}
\fontsize{7.4}{9.3}\selectfont

\end{minipage}
\endgroup
\vspace{-4mm}
\end{table*}

\section{Experiments and Results}
\label{sec:experiments}

Section~\ref{sec:introduction} hypothesized that a frozen visual encoder can supply the machinery for organizing local structure, while EEG-specific learning is confined to an adapter trained via cross-window prediction. In our experiments, we test and study in depth this hypothesis through four research questions. \textbf{RQ1:} Can a frozen visual encoder serve as a competitive EEG backbone without large-scale pretraining on EEG? \textbf{RQ2:} How should multichannel EEG be tokenized for a frozen visual encoder, and does this require structure-aware adaptation? \textbf{RQ3:} Does cross-window prediction with distribution regularization suffice to train this interface without labels, and is the regularizer
essential? \textbf{RQ4:} Does spatiotemporal position conditioning contribute to learning?

We address the above questions in the main experiments.
\hyperref[app:tokenization_geometry]{Appendix~\ref*{app:tokenization_geometry}}
discusses EEG tokenization and electrode geometry, while
\hyperref[app:preprocessing]{Appendix~\ref*{app:preprocessing}} and
\hyperref[app:adapter]{Appendix~\ref*{app:adapter}}
detail EEG preprocessing and the EEG-to-visual adapter, respectively.
Additional TUEV studies examine backbone choice
(\hyperref[app:tuev_backbones]{Appendix~\ref*{app:tuev_backbones}}),
visual pretraining
(\hyperref[app:tuev_pretraining]{Appendix~\ref*{app:tuev_pretraining}}),
input resolution
(\hyperref[app:tuev_resolution]{Appendix~\ref*{app:tuev_resolution}}),
channel arrangement
(\hyperref[app:tuev_layout]{Appendix~\ref*{app:tuev_layout}}),
and time--frequency normalization
(\hyperref[app:tuev_normalization]{Appendix~\ref*{app:tuev_normalization}}).

\noindent\textbf{Datasets.} We evaluate our method on two datasets from the Temple University EEG Corpus. (1) \textbf{TUEV}~\citep{TUEV} consists of six-class EEG event classification, including spike-and-sharp-wave (SPSW), generalized periodic epileptiform discharges (GPED), periodic lateralized epileptiform discharges (PLED), eye movement (EYEM), artifact (ARTF), and background (BCKG). Each 5-second sample is partitioned into five 1-second frames. (2) \textbf{TUAB}~\citep{TUAB} targets binary abnormal EEG classification. 
Each 10-second sample is partitioned into five 2-second frames.

\noindent\textbf{Baselines.} We compare against two categories of models. \emph{(1) Task-specific models} that are trained from scratch on the target dataset including EEGNet~\citep{EEGNet}, EEGConformer~\citep{EEGConformer}, SPaRCNet~\citep{SPaRCNet}, ContraWR~\citep{ContraWR}, CNN-Transformer~\citep{CNN-Transformer}, FFCL~\citep{FFCL}, and ST-Transformer~\citep{ST-Transformer}. \emph{(2) EEG foundation models} that are pretrained on large-scale EEG corpora and subsequently fine-tuned on the downstream task, including BIOT~\citep{BIOT}, LaBraM~\citep{LaBraM}, CBraMod~\citep{CBraMod}, WaveBrain~\citep{WaveBrain}, and
REVE-Base~\citep{REVE}. REVE was pretrained on more than 60{,}000 hours of EEG from 25{,}000 subjects, whereas LaBraM and CBraMod were pretrained on corpora comprising several thousand hours of EEG. Results for the task-specific models and BIOT are taken from prior publications, whereas the results for LaBraM, CBraMod, WaveBrain, and REVE-Base were obtained from our own runs rather than from the original publications.

\noindent\textbf{Metrics.} We report balanced accuracy (BA), Cohen's $\kappa$ and weighted F1 for TUEV and  balanced accuracy, AUROC, and AUC-PR for binary classification for TUAB. Additionally we report mean\,$\pm$\,standard deviation over five different random seeds.

\begin{figure}[t]
    \centering
    \includegraphics[width=\linewidth]{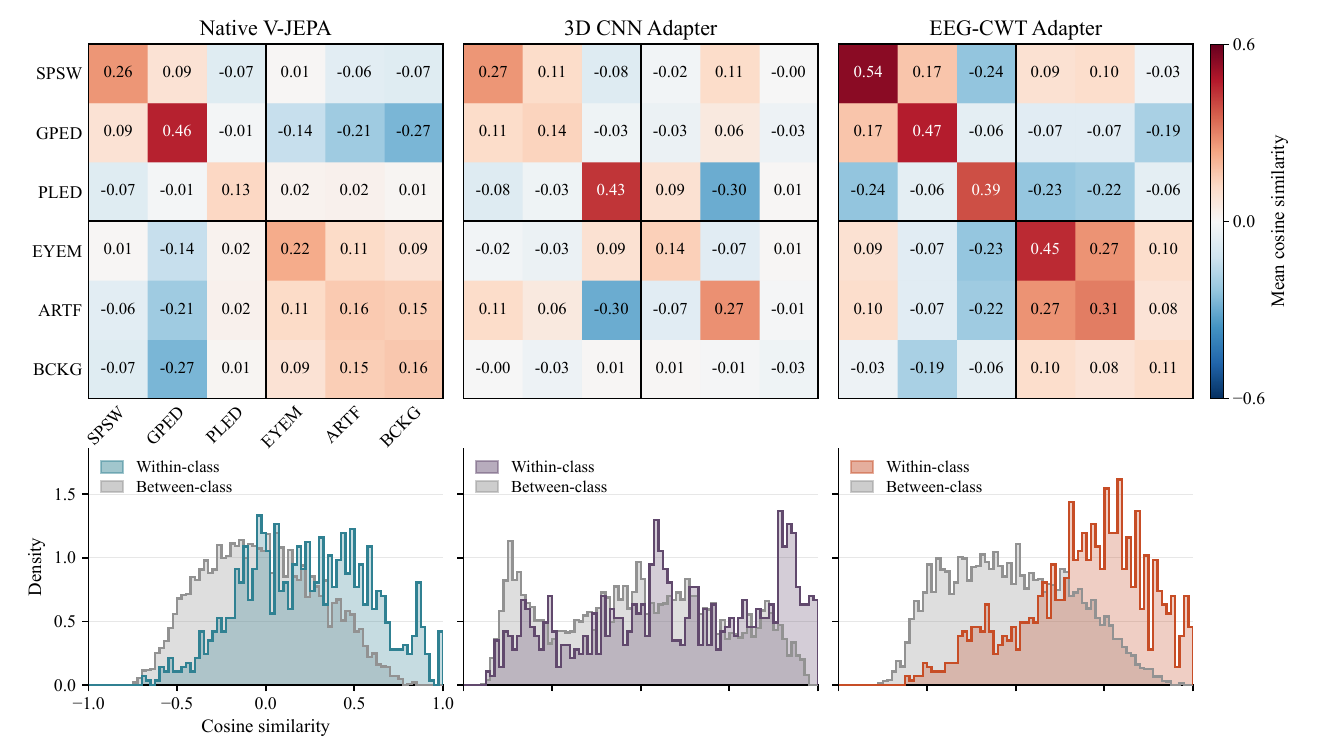}
    \caption{
    Class-mean cosine similarity (top) and within- vs.\ between-class pairwise similarity (bottom) of features for three interfaces under identical supervision. EEG-CWT adapter yields compact within-class and well-separated between-class structure.
    }
    \label{fig:representation_similarity}
    \vspace{-3mm}
\end{figure}

\begin{table*}[t]
\centering
\caption{
Comparison of adapter architectures on TUAB and TUEV
(mean $\pm$ standard deviation).
Higher is better for all metrics.
}
\label{tab:adapter_ablation}
\small
\setlength{\tabcolsep}{4pt}
\renewcommand{\arraystretch}{1.15}

\resizebox{\linewidth}{!}{%
\begin{tabular}{@{}lcccccc@{}}
\toprule
\multirow{2}{*}{\textbf{Adapter Architecture}}
& \multicolumn{3}{c}{\textbf{TUAB}}
& \multicolumn{3}{c}{\textbf{TUEV}} \\
\cmidrule(lr){2-4}\cmidrule(lr){5-7}
& \textbf{BA} & \textbf{AUC-PR} & \textbf{AUROC}
& \textbf{BA} & \textbf{Cohen's $\kappa$}
& \textbf{Weighted F1} \\
\midrule

Native V-JEPA (3D CNN)
& $0.7880 \pm 0.0020$
& $0.8409 \pm 0.0037$
& $0.8442 \pm 0.0015$
& $0.5880 \pm 0.0160$
& $0.7064 \pm 0.0114$
& $0.8426 \pm 0.0061$ \\

3D CNN Adapter
& $0.7911 \pm 0.0025$
& $0.8501 \pm 0.0027$
& $0.8736 \pm 0.0036$
& $0.5840 \pm 0.0181$
& $0.5518 \pm 0.0212$
& $0.7743 \pm 0.0126$ \\

\textbf{EEG-CWT Adapter}
& $\mathbf{0.8140} \pm 0.0023$
& $\mathbf{0.8961} \pm 0.0011$
& $\mathbf{0.8926} \pm 0.0025$
& $\mathbf{0.6835} \pm 0.0119$
& $0.6498 \pm 0.0277$
& $0.8110 \pm 0.0135$ \\

\bottomrule
\end{tabular}%
}
\end{table*}

\subsection{How Does a Frozen Visual Encoder Compare to EEG Foundation Models?}
\label{sec:comparison}
RQ1 examines whether a frozen visual encoder can support competitive EEG classification without EEG pretraining of the backbone.
Table~\ref{tab:main_results} compares vNeuro with baselines on TUAB and TUEV. The visual backbone remains frozen throughout both stages: Stage~1 trains the EEG adapter and auxiliary forecasting modules, while Stage~2 fine-tunes the adapter and classification head.

On TUAB, vNeuro-B achieves 81.40\% balanced accuracy, exceeding
REVE-Base (80.10\%) by 1.30 percentage points and ST-Transformer
(79.66\%) by 1.74 points. On TUEV, vNeuro-G reaches 68.73\%,
outperforming CBraMod (56.96\%) by 11.77 points among the reported
configurations, while vNeuro-B reaches 68.35\%.
However, Gigantic improves over Base by only 0.38 points on TUEV,
while Base performs best on TUAB. These limited scaling gains may
be related to the compact $4\times16$ token grid (64 tokens per frame),
a hypothesis requiring further ablation. Together, these results
support a frozen visual encoder as a competitive EEG backbone when
combined with EEG-specific adaptation, offering a complementary route
to large-scale EEG backbone pretraining.

\subsection{How Should Multichannel EEG Be Tokenized for a Visual Encoder? }
RQ2 examines how to tokenize multichannel EEG for a frozen visual encoder and whether this demands structure-aware adaptation. We first compare 17 EEG-to-image representations with frozen encoders (Table~\ref{tab:tuev_representations}). We then compare three interfaces under the same frozen encoder and supervision (Table~\ref{tab:adapter_ablation}), and examine the class structure of their representations (Figure~\ref{fig:representation_similarity}) to locate where the accuracy differences arise.

\begin{table}[t]
    \centering
    \caption{Representation comparison on TUEV with frozen-feature probes (\%). Bold marks the
    highest reported value per metric within each backbone.}
    \label{tab:tuev_representations}
    \vspace{3pt}
    \small
    \setlength{\tabcolsep}{5pt}
    \begin{tabular}{@{}lrrrrrrrr@{}}
        \toprule
        & \multicolumn{4}{c}{\textbf{DINOv3-B (86M)}}
        & \multicolumn{4}{c}{\textbf{CLIP ViT-B/32 (88M)}} \\
        \cmidrule(lr){2-5} \cmidrule(lr){6-9}
        Representation & Acc. & BA & F1 & AUROC
        & Acc. & BA & F1 & AUROC \\
        \midrule
        CWT
        & 85.1 & $\mathbf{67.5} \pm 2.2$ & \textbf{65.6} & \textbf{95.9}
        & 85.7 & \textbf{65.8} & 62.1 & 94.6 \\
        S-transform
        & 84.8 & $66.1 \pm 1.9$ & 62.6 & 95.0
        & \textbf{87.5} & 62.7 & 62.3 & \textbf{95.5} \\
        Recurrence
        & 83.3 & $60.8 \pm 0.8$ & 59.7 & 89.7
        & 84.8 & 62.0 & \textbf{63.5} & 89.1 \\
        STFT
        & 83.1 & $60.2 \pm 2.4$ & 57.9 & 94.0
        & 83.9 & 49.2 & 49.2 & 87.3 \\
        Raw
        & 82.5 & $59.9 \pm 1.6$ & 58.7 & 92.4
        & 82.2 & 58.1 & 58.3 & 94.1 \\
        SWT
        & \textbf{86.3} & $58.7 \pm 1.2$ & 59.0 & 93.0
        & 84.4 & 52.3 & 53.5 & 89.6 \\
        HHT
        & 83.6 & $56.4 \pm 2.7$ & 55.4 & 91.5
        & 86.2 & 51.6 & 54.1 & 90.2 \\
        Multitaper
        & 81.7 & $56.3 \pm 1.7$ & 56.4 & 92.7
        & 79.9 & 53.5 & 51.5 & 92.4 \\
        DWT
        & 85.2 & $56.2 \pm 1.5$ & 55.6 & 91.3
        & 84.4 & 55.6 & 55.6 & 90.3 \\
        GASF
        & 82.1 & $55.8 \pm 1.8$ & 56.9 & 88.7
        & 79.5 & 55.1 & 54.6 & 89.4 \\
        MTF
        & 82.2 & $53.7 \pm 1.9$ & 53.2 & 88.5
        & 80.5 & 56.5 & 52.8 & 90.0 \\
        GADF
        & 79.2 & $53.2 \pm 1.4$ & 55.0 & 87.8
        & 82.6 & 58.0 & 60.5 & 89.8 \\
        Wavelet packet
        & 80.1 & $51.4 \pm 2.5$ & 51.3 & 90.8
        & 80.0 & 41.2 & 41.0 & 89.0 \\
        Bicoherence
        & 79.9 & $45.7 \pm 1.0$ & 45.0 & 88.4
        & 80.1 & 41.4 & 40.2 & 86.8 \\
        FFT
        & 77.1 & $44.0 \pm 1.8$ & 42.9 & 87.0
        & 74.8 & 46.3 & 41.9 & 89.4 \\
        Welch
        & 70.6 & $42.8 \pm 1.7$ & 40.4 & 89.2
        & 71.6 & 39.2 & 37.6 & 85.8 \\
        PAC
        & 73.1 & $36.0 \pm 0.7$ & 35.6 & 80.6
        & 75.9 & 35.6 & 35.6 & 80.9 \\
        \bottomrule
    \end{tabular}
\end{table}

\begin{figure}[t]
    \centering
    \includegraphics[width=\linewidth]{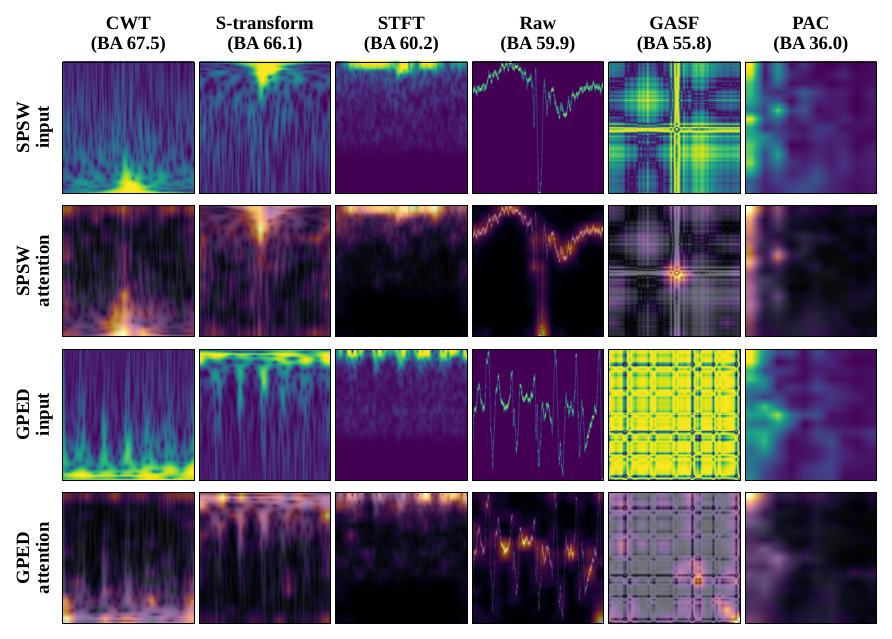}
    \caption{Model input (odd rows) and final-layer CLS attention of frozen
    DINOv3-B at 224 pixels (even rows) for one SPSW and one GPED event,
    one channel each. Columns are ordered by DINOv3-B BA from
    Table~\ref{tab:tuev_representations}.}
    \label{fig:tuev_repr_attention}
\end{figure}

\begin{figure}[t]
    \centering     \includegraphics[width=\linewidth]{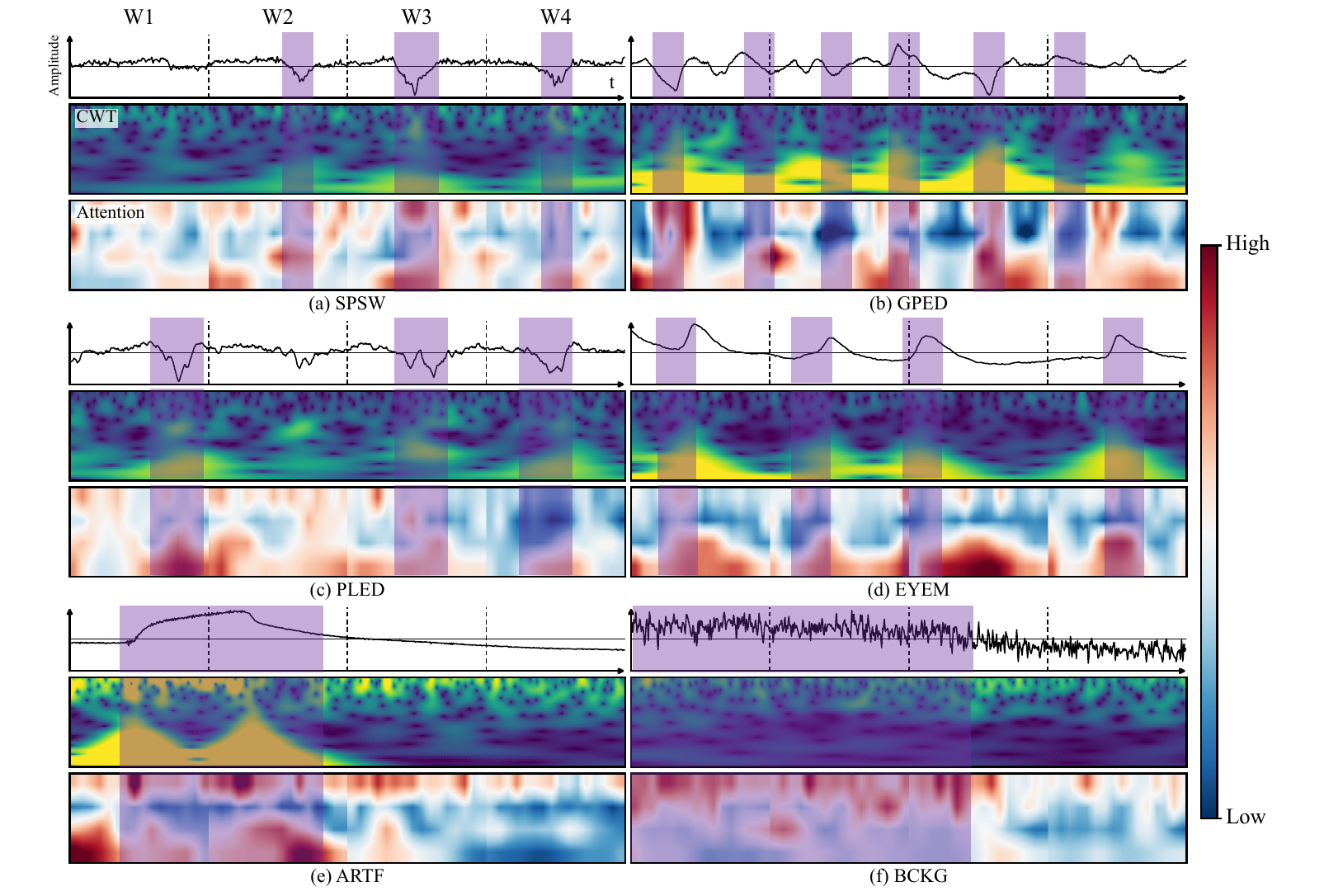}
    \caption{
     Attention maps of the frozen encoder across six TUEV event classes. From top to bottom, each panel shows the waveform of the displayed lead, its CWT map, and the attention assigned by the encoder relative to a uniform distribution. Red and blue indicate above- and below-uniform attention, respectively, revealing class-dependent emphasis on transient discharges, rhythmic bursts, and sustained low-frequency activity. Shaded regions highlight salient waveform events for visual alignment with the attention maps.
    }
    \label{fig:heatmap}
    \vspace{-4mm}
\end{figure}

\paragraph{Which representation should the encoder see?}
We probe frozen DINOv3-B~\citep{DINOv3} and CLIP ViT-B/32~\citep{CLIP} encoders on TUEV, training only a classification head on channel-averaged embeddings. This isolates the input representation from the learned adapter, so these numbers are not directly comparable to Table~\ref{tab:main_results}; the protocol is given in \hyperref[app:tuev]{Appendix~\ref*{app:tuev}}. CWT yields the highest BA for both backbones, while PAC ranks last (Table~\ref{tab:tuev_representations}). The gap is 31.5 percentage points for DINOv3-B and 30.2 for CLIP, highlighting sensitivity to the EEG-to-image representation. The two continuous time--frequency transforms, CWT and the S-transform, rank first and second on DINOv3-B. CLIP results use a single seed and are preliminary.

Figure~\ref{fig:tuev_repr_attention} shows the final-layer CLS attention of frozen DINOv3-B for one SPSW and one GPED event under six representations spanning the ranking of Table~\ref{tab:tuev_representations}. In CWT and the S-transform, the SPSW spike appears as a localized broadband transient that draws most of the attention, and the GPED discharges appear as repeated transients. STFT concentrates both energy and attention in one band along the edge of the map, GASF attention collapses onto single crossing points, and PAC attention is diffuse. These maps are qualitative illustrations of one event and one channel per class, not a quantitative analysis.

\paragraph{How should the representation be tokenized?}
Figure~\ref{fig:representation_similarity} shows pairwise cosine similarities between features extracted from the same class-balanced set of samples. 
Native V-JEPA features exhibited substantial overlap between the two distributions, and the 3D CNN adapter provided only partial separation. In contrast, the EEG-CWT adapter shifted within-class similarities toward larger values while keeping between-class similarities lower. It notably increased the within-class similarity of SPSW from (0.26) to (0.54), PLED from (0.13) to (0.39), and EYEM from (0.22) to (0.45). It also reduced the similarity between easily confused SPSW and PLED events from (-0.07) to (-0.24), yielding more class-discriminative representations.

\paragraph{What the adapted encoder attends to.} Given adapted tokens, attention over the CWT map (Figure~\ref{fig:heatmap}) follows the events present in the signal rather than being uniform. The frozen encoder raises attention at slow deflections, after-going slow waves, and rhythmic activity in the frequency rows carrying their energy, without any EEG-specific pretraining of its own, while the sharp component of discharges receives below-uniform attention.

In summary, our answer to RQ2 is that EEG should be tokenized with a representation that exposes local time--frequency structure, together with a front-end that preserves this structure on the encoder's token grid. Such structure-aware adaptation is necessary but not sufficient on its own, since performance also depends on how the interface is trained, which we examine in Sec.~\ref{sec:distribution_ablation}.

\subsection{Is Distribution Regularization Necessary? }
\label{sec:distribution_ablation}

RQ3 asks whether cross-window forecasting with distribution regularization suffices to train the interface without labels, and whether the regularizer is necessary. As hypothesized in Section~\ref{sec:method}, naive forecasting without regularization can admit a degenerate solution where representations collapse into trivial states. We validate this hypothesis in a strictly controlled setting: holding the backbone, adapter architecture, and readout fixed while varying only the Stage~1 pre-training objective.

\paragraph{Is the regularizer necessary?}

\begin{figure}[t]
    \centering

    \begin{minipage}{\linewidth}
        \centering

        \captionof{table}{
        Effect of distribution regularization on downstream EEG classification.
        All variants retain the same latent prediction objective and differ only
        in the distribution regularizer.
        Results are reported as mean $\pm$ standard deviation.
        }
        \label{tab:distribution_ablation}

        \vspace{2pt}

        \resizebox{\linewidth}{!}{%
        \begin{tabular}{lcccccc}
            \toprule

            \multirow{2}{*}{\textbf{Regularization}}
            & \multicolumn{3}{c}{\textbf{TUAB}}
            & \multicolumn{3}{c}{\textbf{TUEV}} \\

            \cmidrule(lr){2-4}
            \cmidrule(lr){5-7}

            &
            \textbf{BA} &
            \textbf{AUC-PR} &
            \textbf{AUROC} &
            \textbf{BA} &
            \textbf{Cohen's $\kappa$} &
            \textbf{Weighted F1} \\

            \midrule

            Prediction Only
            & $0.8069 \pm 0.0031$
            & $0.8803 \pm 0.0039$
            & $0.8882 \pm 0.0017$
            & $0.6585 \pm 0.0148$
            & $0.6431 \pm 0.0394$
            & $0.8066 \pm 0.0242$ \\

            \textbf{Prediction + SIGReg}
            & $\mathbf{0.8140} \pm 0.0023$
            & $\mathbf{0.8961} \pm 0.0011$
            & $\mathbf{0.8926} \pm 0.0025$
            & $\mathbf{0.6835} \pm 0.0119$
            & $\mathbf{0.6498} \pm 0.0277$
            & $\mathbf{0.8110} \pm 0.0135$ \\

            \bottomrule
        \end{tabular}%
        }

    \end{minipage}
    \vspace{0.8em}

    \includegraphics[width=\linewidth]{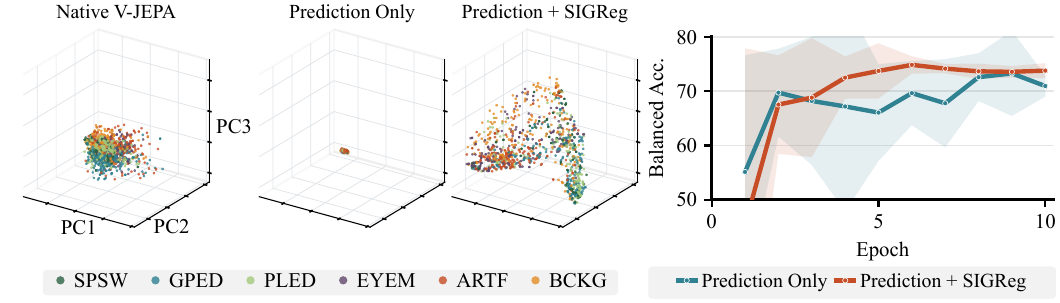}

    \caption{
    PCA visualization of the encoder representations
    under different distribution regularization strategies.
    Colors indicate the ground-truth EEG event labels.
    }
    \label{fig:pca3d_2}
    \vspace{-1mm}
\end{figure}

The pretrained V-JEPA encoder yields well-spread representations (Figure~\ref{fig:pca3d_2}, left), but this property is not preserved when the EEG interface is trained with the latent prediction objective alone.
Since the interface is trainable, it can reduce the prediction loss by mapping
inputs into a narrow region where targets become trivially predictable:
the representations shrink into a near-degenerate cluster (middle), downstream
training fluctuates across epochs (right), and TUEV BA drops to 0.6585.
Adding SIGReg keeps the representations spread out, stabilizes convergence,
and improves BA on both TUEV (0.6585$\rightarrow$0.6835) and TUAB
(0.8069$\rightarrow$0.8140), with the larger gain on the fine-grained
six-class TUEV task (Table~\ref{tab:distribution_ablation}).

\subsubsection{Does Position Conditioning Contribute to Learning?}
\label{sec:condition_ablation}

\begin{table}[htbp]
\centering
\caption{
Ablation study on spatiotemporal conditioning.
Results are reported as mean $\pm$ standard deviation.
Higher is better for all metrics.
}
\label{tab:condition_ablation}

\begingroup
\fontsize{8}{9.6}\selectfont
\setlength{\tabcolsep}{4pt}
\renewcommand{\arraystretch}{1.25}

\resizebox{\linewidth}{!}{%
\begin{tabular}{@{}lcccccc@{}}
\toprule[0.8pt]

\multirow{2}{*}{\textbf{Architecture}}
& \multicolumn{3}{c}{\textbf{TUAB}}
& \multicolumn{3}{c}{\textbf{TUEV}} \\

\cmidrule(lr){2-4}
\cmidrule(lr){5-7}

&
\textbf{BA} &
\textbf{AUC-PR} &
\textbf{AUROC} &
\textbf{BA} &
\textbf{Cohen's $\kappa$} &
\textbf{Weighted F1} \\

\midrule[0.45pt]

w/o Condition
& $0.8034 \pm 0.0024$
& $0.8771 \pm 0.0069$
& $0.8787 \pm 0.0015$
& $0.6725 \pm 0.0183$
& $0.6483 \pm 0.0199$
& $0.8099 \pm 0.0100$ \\

\textbf{w/ 4D Condition}

& $\mathbf{0.8140} \pm 0.0023$
& $\mathbf{0.8961} \pm 0.0011$
& $\mathbf{0.8926} \pm 0.0025$
& $\mathbf{0.6835} \pm 0.0119$
& $\mathbf{0.6498} \pm 0.0277$
& $\mathbf{0.8110} \pm 0.0135$\\

\bottomrule[0.8pt]
\end{tabular}%
}
\vspace{-3mm}
\endgroup
\end{table}

Conditioning the predictor on the 4D lead--window coordinates of Sec.~\ref{sec:method} adds a modest, consistent gain (0.8034 → 0.8140 and 0.6725 → 0.6835, Table~\ref{tab:condition_ablation}); its design target, varying electrode configurations, is not exercised by the single-montage benchmarks used here.
In summary, the results revealed a clear division of labor within the self-supervised objective. Latent forecasting encouraged the interface to preserve information about future EEG dynamics, while distribution regularization prevented this predictive task from being satisfied through a collapsed representation. 
Their combination therefore provided a stable label-free mechanism for adapting visual representations to EEG.

%% file: sections/Conclusion.tex
\section{Conclusion}

We presented vNeuro, an EEG vision model that transferred representations learned from natural video to EEG without pretraining a large EEG-specific backbone. \method transformed multichannel time--frequency representations into topology-aware visual tokens through a lightweight interface and adapted them on unlabeled EEG using latent forecasting and distribution regularization, while keeping the visual encoder fixed. 
We evaluated 17 input formulations spanning raw signals, global spectra, windowed and continuous time--frequency transforms, wavelets, phase-based methods, and time-series imaging. 
CWT produced the strongest representations.
On TUAB and TUEV, \method achieved balanced accuracies of (81.40\%) and (68.35\%), respectively, reaching (68.73\%) on TUEV with the ViT-G backbone. These results were competitive with EEG foundation models pretrained on substantially larger neural-recording corpora. Ablation and representation analyses further showed that the EEG-to-visual token mapping and regularized self-supervised adaptation both contributed to downstream performance. Together, the findings demonstrated that visual pretraining provided effective structural priors for EEG and established EEG vision models as a complementary direction to signal-native pretraining. Broader evaluation across datasets, acquisition settings, and electrode configurations remained necessary to establish the generality of this transfer.

%% file: sections/AI_statement.tex
\section*{AI Use Statement}
We used OpenAI ChatGPT to check references, LaTeX formatting, and consistency between the mathematical descriptions and the code implementation. Its outputs served as suggestions for verification. The authors remain responsible for the accuracy of the manuscript, references, mathematical statements, experimental claims, and related research materials.

\section*{Ethics Statement}
This study uses existing, de-identified clinical EEG recordings from TUAB and TUEV, both derived from the Temple University Hospital EEG Corpus. Access to and use of each dataset remain subject to its respective license and data-use requirements. Our experiments evaluate EEG classification on these benchmarks. Performance on these datasets does not establish clinical utility or generalization to other patient populations, hospitals, or acquisition settings; these require separate evaluation.

\section*{Reproducibility Statement}
Section~\ref{sec:method} and Appendix~\ref{app:implementation} describe
the preprocessing, EEG-to-token adapter, frozen visual encoder,
position-conditioned predictor, learning objectives, and supervised
readout. These descriptions distinguish the four-frame context and
one-frame target used in Stage~1 from the first-four-frame input used
for classification in Stage~2. Feature-normalization statistics are
estimated on the training set and held fixed, and checkpoints are
selected by validation balanced accuracy. The documented TUAB
multi-seed runs repeat Stage~2 from a shared Stage~1 checkpoint and
normalization statistics; they do not represent independent repetitions
of the complete two-stage pipeline. Original EEG data must be obtained
through the provider's access procedure.

\clearpage

%% file: appendix/appendix.tex
\clearpage
\startcontents[appendix]
\section*{Appendix}
\printcontents[appendix]{}{1}{\setcounter{tocdepth}{2}}
\clearpage

\section{Extended Related Work}
\label{app:extended_related_work}

\subsection{EEG Tokenization and Electrode Geometry}
\label{app:tokenization_geometry}

EEG tokenization determines what constitutes a local unit of
representation. TFM-Tokenizer~\citep{pradeepkumar2026tokenizing}
learns a discrete vocabulary of time--frequency motifs from individual
channels, whereas REVE~\citep{REVE} associates signal patches with
electrode--time coordinates. These approaches highlight two distinct
forms of structure: locality within a signal and relationships between
recording locations. The distinction becomes particularly relevant
for bipolar EEG, where each lead is defined by two ordered electrode
endpoints rather than a single location. A lead midpoint alone
cannot retain this endpoint structure. In vNeuro, local tokens
represent time--frequency regions after joint lead processing,
while a separate branch introduces bipolar geometry through
token gating. This separates the spatial organization expected
by the visual backbone from the electrode relationships used
to condition its inputs.

\subsection{Predictive Learning and Distribution Regularization}
\label{app:predictive_regularization}

LeWorldModel~\citep{LeWM} combines next-state latent prediction with
distribution regularization for learning action-conditioned visual
dynamics. Its formulation motivates predictive learning without
reconstructing observations. Our setting instead concerns
observational EEG sequences: the predictor is conditioned on lead
and temporal information, and forecasting provides a learning
signal for the interface to a frozen visual backbone.

The regularization mechanism follows
LeJEPA~\citep{LeJEPA}, which introduces SIGReg to compare randomly
projected embeddings with a Gaussian reference.
We adopt this existing mechanism to discourage collapse during
EEG adaptation. Freezing the backbone does not by itself eliminate
this risk, because the trainable adapter and state projector can
still produce uninformative states. Our contribution concerns
the integration of these learning objectives with an EEG-specific
token interface and transferred visual representations.

\section{Implementation Details}
\label{app:implementation}

This appendix expands the main-text computation from the complete data
flow to individual modules and optimization rules. Stage~1 transforms
five consecutive EEG frames into a four-frame context and a one-frame
target, encodes them separately, and learns by forecasting the target
state with distribution regularization. Stage~2 retains the learned
adapter and frozen visual Transformer, and trains a classifier on the
full token grids of the first four frames.

For one sample, $X_t$ denotes the multilead CWT representation of frame
$t$, $L_t$ its local tokens, and $H_t$ its contextualized backbone tokens.
The pooled state $e_t$ is used only for the self-supervised objectives.
We omit the sample index until defining the losses; all frame indices
refer to their order within the original five-frame sample.

\subsection{EEG preprocessing and frame construction}
\label{app:preprocessing}

\paragraph{Signals and frame duration.}
Inputs contain $C=16$ bipolar leads sampled at 256~Hz. TUAB signals are converted from volts to
microvolts when required. Each TUAB sample spans ten seconds
and is divided into five non-overlapping two-second frames. Each TUEV
sample spans five seconds and is divided into five one-second frames.
The shared montage uses the ordered bipolar chains FP1--F7--T3--T5--O1,
FP2--F8--T4--T6--O2, FP1--F3--C3--P3--O1, and
FP2--F4--C4--P4--O2, yielding four leads per chain. This order is
preserved in both signal processing and lead geometry.

\paragraph{Time--frequency representation.}
For each lead and frame, we compute a continuous wavelet transform
using PyWavelets and the complex Morlet wavelet
\texttt{cmor1.5-1.0}. The transform uses 64 linearly spaced frequencies
from 45 to 1~Hz in descending order. TUAB uses all 512 samples
of each two-second frame before resizing its time axis; TUEV uses the
256 samples of each one-second frame.

Let $W_{t,c}$ be the complex CWT coefficients and
$A_{t,c}=\log(1+|W_{t,c}|)$ the compressed magnitudes. Denote by
$q_{1,t,c}$ and $q_{99,t,c}$ the first and ninety-ninth percentiles of
$A_{t,c}$, computed separately within each lead and frame. We form
\begin{equation}
    \begin{aligned}
        B_{t,c}&=\operatorname{clip}\!\left(
        \frac{A_{t,c}-q_{1,t,c}}
        {q_{99,t,c}-q_{1,t,c}+\epsilon_{t,c}},0,1\right),\\
        \epsilon_{t,c}&=10^{-6}
        \max(|q_{1,t,c}|,|q_{99,t,c}|,10^{-300}).
    \end{aligned}
    \label{app:eq:cwt_normalization}
\end{equation}
The normalized values are multiplied by 255 and converted to unsigned
eight-bit integers. Bilinear resizing, when required, produces a
$64\times256$ map, which is divided by 255 to obtain the adapter input:
\begin{equation}
    X\in[0,1]^{T\times C\times64\times256},
    \qquad T=5,\quad C=16.
    \label{eq:eeg_input}
\end{equation}
The last two axes index frequency and within-frame time. At this point,
each lead retains its own map.

\paragraph{Context--target separation.}
Before any adapter operation, we split $X$ into $X^c=X_{1:4}$ and
$X^y=X_5$. Thus the temporal adapter and visual Transformer can exchange
information among the four context frames, but cannot access the target
frame when producing context features. The target is processed in a
separate one-frame call with shared parameters. This isolation applies
to the model's frame-level inputs; the upstream signal pipeline includes
offline filtering and is not claimed to be strictly causal. Stage~2 uses
only $X_{1:4}$: the first eight seconds of TUAB or the first four
seconds of TUEV.

\subsection{EEG-to-visual adapter}
\label{app:adapter}

The adapter $A_\phi$ combines a local CNN, a parallel lead-geometry
branch, temporal mixing, and projection to backbone width. Its local
and topology operations are applied independently to each supplied
frame; only the temporal convolution mixes frames within the supplied
clip.

\paragraph{Local time--frequency tokens.}
The shared CNN treats the 16 leads as input channels. Its first
$1\times1$ convolution mixes lead values at each time--frequency
location; subsequent layers extract local patterns while reducing the
grid resolution. The layers are listed in Table~\ref{tab:adapter_cnn}.
The output is reshaped from $128\times4\times16$ to
\begin{equation}
    L_t=\operatorname{CNN}_{\phi}(X_t)
    \in\mathbb{R}^{P\times128},
    \qquad P=4\times16=64.
    \label{eq:local_tokens}
\end{equation}
Here the four rows index frequency and the 16 columns index
within-frame time. Each token summarizes a time--frequency region
after processing all leads. The grid therefore contains 64
signal-feature locations; its columns do not represent electrodes.
The CNN weights are shared across frames and across the context and
target calls.

\begin{table}[htbp]
    \centering
    \caption{Local CNN configuration. Kernel size, stride, and padding
    apply to both time--frequency axes. Shapes exclude sample and frame axes.}
    \label{tab:adapter_cnn}
    \small
    \begin{tabular}{lcccccc}
        \hline
        Layer & Channels & Kernel & Stride & Padding & Activation & Output grid \\
        \hline
        Conv 1 & $16\to32$ & 1 & 1 & 0 & GELU & $64\times256$ \\
        Conv 2 & $32\to64$ & 3 & 2 & 1 & GELU & $32\times128$ \\
        Conv 3 & $64\to128$ & 3 & 2 & 1 & GELU & $16\times64$ \\
        Conv 4 & $128\to128$ & 4 & 4 & 0 & None & $4\times16$ \\
        \hline
    \end{tabular}
\end{table}

\paragraph{Lead descriptors and geometry.}
A parallel branch retains a lead axis to condition the mixed local
features on electrode geometry. Each original CWT map is reduced by
adaptive average pooling to $4\times8$, flattened, and mapped to a
64-dimensional descriptor:
\begin{equation}
    v_{t,c}=\operatorname{LN}\!\left(
    \operatorname{GELU}\!\left(
    W_s\operatorname{vec}(\operatorname{Pool}_{4\times8}(X_{t,c}))+b_s
    \right)\right).
    \label{eq:lead_summary}
\end{equation}
The linear map has input width 32 and output width 64. Stacking the
descriptors yields $V_t\in\mathbb{R}^{C\times64}$.

Each bipolar lead $i$ has ordered positive and negative electrode
positions $r_i^+$ and $r_i^-$, taken from a fixed endpoint-coordinate table. For
$\sigma,\tau\in\{+,-\}$, define
$d_{ij}^{\sigma\tau}=\|r_i^\sigma-r_j^\tau\|_2$ in meters. Let
$s_{ij}$ equal one when distinct leads $i$ and $j$ share a physical
electrode and zero otherwise, including $s_{ii}=0$. These features
produce a learned additive attention bias for head $h$:
\begin{equation}
    b_{ij}^{(h)}=(w^{(h)})^\top
    [d_{ij}^{++},d_{ij}^{+-},d_{ij}^{-+},d_{ij}^{--},s_{ij}]^\top,
    \qquad w^{(h)}\in\mathbb{R}^5.
    \label{eq:topology_bias}
\end{equation}
Four-head self-attention adds this bias to the scaled query--key
logits before softmax. Each head has width $d_h=16$; writing its
query, key, and value projections as $Q^{(h)},K^{(h)},V^{(h)}$ gives
\begin{equation}
    O_t^{(h)}=
    \operatorname{softmax}_{j}\!\left(
    \frac{Q_t^{(h)}(K_t^{(h)})^\top}{\sqrt{d_h}}+b^{(h)}\right)
    V_t^{(h)}.
    \label{app:eq:lead_attention_heads}
\end{equation}
Concatenating the heads and applying the attention output projection
forms $\operatorname{MHA}_{\mathrm{lead}}(V_t;b)$. A residual connection
and LayerNorm then give
\begin{equation}
    \widetilde V_t=\operatorname{LN}\!\left(
    V_t+\operatorname{MHA}_{\mathrm{lead}}(V_t;b)\right).
    \label{eq:lead_attention}
\end{equation}
The four endpoint distances retain the ordering of the bipolar
pairs, while the shared-electrode feature explicitly identifies
intersecting derivations.

\paragraph{Transfer to local tokens.}
Each local token queries the updated lead descriptors through
four-head cross-attention. The query map $q$ consists of LayerNorm at
width 128 followed by a $128\to64$ linear projection. The lead
descriptors supply both keys and values:
\begin{equation}
    \begin{aligned}
        G_t&=\operatorname{Linear}_{64\to128}\!\left(
        \operatorname{MHA}_{\mathrm{cross}}
        (q(L_t),\widetilde V_t,\widetilde V_t)\right),\\
        \widetilde L_t&=L_t\odot(1+\alpha\tanh G_t),
        \qquad\alpha=0.1.
    \end{aligned}
    \label{app:eq:token_gate}
\end{equation}
The geometry bias is used in lead self-attention; cross-attention
reads its updated descriptors without a separate topology mask.
The final $64\to128$ projection has zero-initialized weights and bias,
so the gate initially leaves $L_t$ unchanged. Its multiplicative
factor is bounded between 0.9 and 1.1, permitting feature-wise
adjustments while retaining the original local token. Gating is enabled
in the main method and uses only the CWT maps of the same frame.

\paragraph{Temporal mixing and backbone projection.}
At every grid position, a depthwise one-dimensional convolution
processes the frame axis independently within each of the 128 feature
channels. It uses 128 groups, kernel size three, and padding one.
Residual addition, LayerNorm, and a biased linear projection produce
\begin{equation}
    \begin{aligned}
        U&=\operatorname{LN}\!\left(
        \widetilde L+\operatorname{DWConv}_{t}(\widetilde L)\right),\\
        Z&=UW_E+b_E\in\mathbb{R}^{T'\times P\times E},
        \qquad T'\in\{4,1\}.
    \end{aligned}
    \label{eq:temporal_mixing}
\end{equation}
The convolution is noncausal within the supplied clip. Because the
four-frame context and one-frame target were already separated,
its receptive field cannot cross their boundary. The grid positions
are preserved throughout this operation.

Backbone widths are $E=768$, 1024, and 1664 for the Base, Large, and
Gigantic variants. Flattening $Z$ in chronological, frequency-row,
and time-column order gives $T'P$ embeddings. The positional grid
metadata $(T',4,16)$ is passed alongside them to the visual Transformer.
All local, geometry-conditioned, temporal, and projection parameters
belong to the trainable adapter $\phi$.

\subsection{Frozen visual encoding and frame-level states}
\label{app:encoding}

\paragraph{Backbone interface.}
The shared adapter and frozen V-JEPA~2.1 Transformer~\citep{vjepa21}
process the two clips in separate forward calls:
\begin{equation}
    \begin{aligned}
        H^c&=F_\Theta(A_\phi(X^c))
        \in\mathbb{R}^{4\times P\times E},\\
        H^y&=F_\Theta(A_\phi(X^y))
        \in\mathbb{R}^{1\times P\times E}.
    \end{aligned}
    \label{eq:context_target_encoding}
\end{equation}
Adapted embeddings enter the pretrained Transformer blocks directly,
bypassing the native patch and video modality embeddings. The backbone
applies its rotary positional mechanism using the supplied grid and
returns contextualized tokens through its final normalization. Its
parameters $\Theta$ remain fixed.

The context call jointly encodes all four frames, allowing attention
across their 256 tokens. The target call contains only the fifth frame's
64 tokens. We write $H_t\in\mathbb{R}^{P\times E}$ for each resulting
frame grid. Shared parameters do not imply that these calls exchange
input tokens.

\paragraph{State construction.}
Forecasting uses one compact state per frame. We average its $P=64$
tokens, apply a shared trainable projector, and normalize the resulting
vector:
\begin{equation}
    \begin{aligned}
        h_t&=\frac{1}{P}\sum_{p=1}^{P}H_{t,p},
        \qquad s_t=\mathcal P_\eta(h_t)\in\mathbb{R}^{d},\\
        e_t&=\sqrt d\,\frac{s_t}{\|s_t\|_2},
        \qquad d=192.
    \end{aligned}
    \label{eq:spherical_state}
\end{equation}
The projector consists of Linear($E,2048$), LayerNorm, GELU, and
Linear($2048,192$). The same projector and normalization are used for
context and target, placing all backbone variants in the same
192-dimensional prediction space.

For nonzero $s_t$, the state has norm $\sqrt d$ and a learnable
direction. If $a$ is uniform on the unit sphere, then
$\mathbb E_a[(a^\top e_t)^2]=\|e_t\|_2^2/d=1$.
This scaling matches the second-moment scale of the standard Gaussian
projection reference used by SIGReg. It does not force the distribution
of states across samples to be Gaussian or prevent every sample from
sharing the same direction.

The states change as the adapter and projector are updated, despite the
fixed backbone parameters. The full grids $H_t$ remain the features
used for supervised classification; the pooled states $e_t$ are
auxiliary representations for Stage~1.

\subsection{Position conditioning and latent forecasting}
\label{app:predictor}

\paragraph{Lead and frame coordinates.}
After pooling the token grid, we supply the predictor with an explicit
condition describing lead configuration and frame order. Following the
four-dimensional position encoding of REVE~\citep{REVE}, let
$z_{t,c}=[r_c;t-1]\in\mathbb{R}^{4}$, where $r_c$ is the bipolar lead
midpoint in meters. Midpoints are fixed and precomputed. They form a separate resource from the
endpoint coordinates used by the topology gate.

\paragraph{Fourier and learned branches.}
Let $\nu_1,\ldots,\nu_{96}$ be the first 96 tuples of
$\{0,1,2,3\}^4$, ordered with the time component varying fastest.
For the Fourier branch, define
$\widetilde z_{t,c}=[r_c;0.1(t-1)]+0.4\mathbf 1_4$. The encoding is
\begin{equation}
    \begin{aligned}
        a_{t,c,m}&=\frac{2\pi}{1+2\times0.4}
        \nu_m^\top\widetilde z_{t,c},
        \qquad m=1,\ldots,96,\\
        \mathcal F(z_{t,c})&=
        [\cos a_{t,c,1},\ldots,\cos a_{t,c,96},
        \sin a_{t,c,1},\ldots,\sin a_{t,c,96}].
    \end{aligned}
    \label{app:eq:fourier_positions}
\end{equation}
The learned branch $g_\xi$ applies a bias-free $4\to192$ linear map,
GELU, and LayerNorm to the original coordinates $z_{t,c}$. We sum the
two branches, normalize each lead encoding, and then average across
leads:
\begin{equation}
    p_t=\frac{1}{C}\sum_{c=1}^{C}
    \operatorname{LN}\!\left(
    \mathcal F(z_{t,c})+g_\xi(z_{t,c})\right)
    \in\mathbb{R}^{d}.
    \label{eq:position_conditioning}
\end{equation}
Averaging occurs after the nonlinear coordinate transformation. The
temporal coordinate is a frame index; its physical duration is two
seconds per step for TUAB and one second per step for TUEV.

\paragraph{Conditioned Transformer predictor.}
The predictor follows LeWorldModel~\citep{LeWM}, with action
conditioning replaced by $p_t$. It contains six causal Transformer
layers at state width 192. Each layer uses 16 attention heads of width
64, for internal attention width 1024, with learned projections to and
from the state space. The feedforward hidden width is 2048 and dropout
is 0.1. Learned temporal embeddings $\tau_t$ are added to input states,
while $p_t$ conditions every block through AdaLN-Zero~\citep{dit}.

A prediction projector $\mathcal Q_\rho$ maps the final context output
to the forecast:
\begin{equation}
    \widehat e_5=\mathcal Q_\rho\!\left(
    \left[\mathcal T_\psi(e_{1:4}+\tau_{1:4};p_{1:4})\right]_4
    \right)\in\mathbb{R}^{d}.
    \label{app:eq:state_forecast}
\end{equation}
Its layers are Linear($192,2048$), LayerNorm, GELU, and
Linear($2048,192$). The output is left unnormalized, and only this
final-position forecast is supervised against $e_5$. We do not train
intermediate predictor outputs to forecast intermediate frames.

The predictor mask is causal over its input positions, but those states
already incorporate the jointly encoded context. The complete forecast
therefore uses all four context frames. The three position mechanisms
serve different interfaces: electrode-endpoint bias conditions the
adapter's lead attention, the rotary grid locates backbone tokens, and
$p_t$ conditions the frame-level predictor.

\subsection{Self-supervised objectives and SIGReg implementation}
\label{app:sigreg}

\paragraph{Prediction objective and gradient paths.}
For a device-local microbatch of $N$ recordings, forecasting minimizes
the sample- and dimension-averaged error
\begin{equation}
    \mathcal L_{\mathrm{pred}}
    =\frac{1}{Nd}\sum_{n=1}^{N}
    \left\|\widehat e_{n,5}-e_{n,5}\right\|_2^2.
    \label{eq:forecasting_loss}
\end{equation}
The fifth-frame state is computed from the same recording as the
context. Both the forecast and target branches receive gradients;
there is no stop-gradient or momentum target encoder. The shared
adapter and state projector consequently learn from both branches.

Prediction alone permits a constant solution: every frame can map to
the same state on the sphere and the predictor can output that state,
obtaining zero error without preserving recording-specific information.
Fixed state norms do not rule out this solution. Distribution
regularization penalizes such concentration across samples.

\paragraph{Projected distribution estimates.}
Sketched Isotropic Gaussian Regularization (SIGReg; \citealp{LeJEPA})
compares one-dimensional projections of the encoded states with a
standard Gaussian reference. Each forward pass samples $K=1024$
independent vectors from $\mathcal N(0,I_d)$ and normalizes them into
unit directions $a_k$. At frame position $t$, the empirical
characteristic function is
\begin{equation}
    \widehat\varphi_{t,k}(\omega)
    =\frac{1}{N}\sum_{n=1}^{N}
    \exp\!\left(\mathrm{i}\omega a_k^\top e_{n,t}\right),
    \qquad \mathrm{i}^2=-1.
    \label{eq:empirical_characteristic_function}
\end{equation}
The average is over recordings at a fixed frame position, producing
five separate distribution estimates. The Gaussian reference has
characteristic function $\varphi_0(\omega)=\exp(-\omega^2/2)$.
SIGReg evaluates their discrepancy at $J=17$ quadrature points:
\begin{equation}
    \mathcal L_{\mathrm{SIG}}
    =\frac{N}{TK}\sum_{t=1}^{T}\sum_{k=1}^{K}\sum_{j=0}^{J-1}
    w_j\left|
    \widehat\varphi_{t,k}(\omega_j)-\exp(-\omega_j^2/2)
    \right|^2,
    \qquad T=5.
    \label{eq:sigreg_loss}
\end{equation}
The penalty acts on the encoded states $e_{1:5}$, including the target,
not on the forecast $\widehat e_5$. A constant encoding becomes a point
mass in every projection and is penalized by this comparison. The
Gaussian is a one-dimensional reference; the encoded vectors remain
on a fixed-radius sphere, and this formulation does not assert an
exact multivariate Gaussian state distribution.

\paragraph{Quadrature and statistical scope.}
The integration points and Gaussian-windowed weights are
\begin{equation}
    \begin{aligned}
        \omega_j&=\frac{3j}{16},\qquad j=0,\ldots,16,\\
        w_j&=\frac{3}{16}\exp(-\omega_j^2/2)
        \begin{cases}
            1,&j\in\{0,16\},\\
            2,&\text{otherwise}.
        \end{cases}
    \end{aligned}
    \label{eq:sigreg_quadrature}
\end{equation}
These weights implement twice the Gaussian-windowed trapezoidal
integral over $[0,3]$, equivalent to integration over $[-3,3]$ by
symmetry. Equation~\eqref{eq:sigreg_loss} additionally retains the
factor $N$ for the local microbatch size.

Features are not gathered across devices or combined across
accumulation steps. Distributed gradient averaging leaves each
characteristic-function estimate local to its forward microbatch;
it does not replace the five estimates by a single distribution of
$5N$ states. Directions are resampled at every forward pass, including
validation.

\paragraph{Joint optimization.}
The full Stage~1 objective is
\begin{equation}
    \mathcal L_{\mathrm{Stage1}}
    =\mathcal L_{\mathrm{pred}}
    +\lambda_{\mathrm{SIG}}\mathcal L_{\mathrm{SIG}},
    \qquad\lambda_{\mathrm{SIG}}=0.09.
    \label{app:eq:joint_objective}
\end{equation}
This coefficient accompanies the batch-size factor and quadrature
normalization above. Optimization updates the adapter $\phi$, state
projector $\eta$, learned position branch $\xi$, predictor $\psi$
including temporal embeddings, and prediction projector $\rho$.
The visual parameters $\Theta$ remain fixed, while gradients propagate
through their operations to the adapter. Prediction links each context
to its subsequent target, and SIGReg constrains how encoded states vary
across recordings at each frame position.

\subsection{Supervised readout and evaluation}
\label{app:classification}

\paragraph{Transfer from Stage~1.}
Stage~2 initializes the adapter from the final Stage~1 checkpoint and
retains the frozen visual Transformer. The auxiliary state projector,
position encoder, predictor, and prediction projector are discarded;
the backbone's rotary positional mechanism remains part of the encoder.
Classification jointly encodes the first four frames and retains all
$4\times64$ output tokens. It therefore reads the original backbone
width $E$, rather than the 192-dimensional forecasting states.

\paragraph{Fixed training-set standardization.}
Using the Stage~1 encoder, we estimate the population mean $\mu_a$ and
standard deviation $\sigma_a$ at each coordinate $a$ of flattened
training-set token features. A coordinate identifies a particular
frame, grid position, and feature dimension. Normalization is
\begin{equation}
    \overline H_a=\frac{H_a-\mu_a}{s_a},
    \qquad
    s_a=\begin{cases}
        \sigma_a,&\sigma_a>10^{-6},\\
        1,&\text{otherwise}.
    \end{cases}
    \label{eq:supervised_normalization}
\end{equation}
The statistics remain fixed while the adapter is trained and are reused
for validation and testing. Each normalized frame is restored to its
$E\times4\times16$ map for spatial readout.

\paragraph{Frame readout and classification.}
A shared ResNet18~\citep{resnet} processes each frame map. Its residual
body uses ImageNet-pretrained weights. The input convolution is replaced
with a trainable $3\times3$, stride-one, $E\to64$ convolution; the
initial max-pooling layer and final classifier are removed. The network
returns a 512-dimensional feature for each frame. These four vectors
are concatenated in temporal order and classified:
\begin{equation}
    f_t=R_\gamma(\overline H_t)\in\mathbb{R}^{512},
    \qquad
    \widehat y=\operatorname{softmax}\!\left(
    C_\zeta([f_1;f_2;f_3;f_4])\right).
    \label{eq:supervised_readout}
\end{equation}
The MLP takes 2048 input features, uses hidden width 256, ReLU, dropout
0.2, and $M$ output logits. Here $M=2$ for TUAB and $M=6$ for TUEV.
The adapter and the complete ResNet18--MLP head are trainable; the
visual Transformer remains frozen.

\paragraph{Weighted and smoothed classification loss.}
Let $\pi_m$ be the training-set proportion of class $m$ and $y_n$ the
integer label of sample $n$. The class weights and smoothed targets are
\begin{equation}
    w_m^{\mathrm{cls}}=
    \frac{\pi_m^{-1/2}}{\sum_{c=1}^{M}\pi_c^{1/2}},
    \qquad
    q_{n,m}=(1-\varepsilon)\mathbf{1}[m=y_n]
    +\frac{\varepsilon}{M},
    \quad\varepsilon=0.1.
    \label{eq:classification_targets}
\end{equation}
For a device-local minibatch of $B$ examples, mean reduction gives
\begin{equation}
    \mathcal L_{\mathrm{cls}}
    =-\frac{\displaystyle
    \sum_{n=1}^{B}\sum_{m=1}^{M}
    w_m^{\mathrm{cls}}q_{n,m}\log\widehat y_{n,m}}
    {\displaystyle\sum_{n=1}^{B}w_{y_n}^{\mathrm{cls}}}.
    \label{eq:supervised_loss}
\end{equation}
The smoothing contribution includes the weights of all classes.
Validation and test losses omit class weights but retain label smoothing.
The loss updates the adapter and classification head jointly.

\paragraph{EMA and model selection.}
Evaluation uses exponential moving averages of the adapter and head
floating-point states, including batch-normalization running statistics.
At optimization update $k$, the decay is
\begin{equation}
    \beta_k=\min\!\left(0.995,\frac{1+k}{10+k}\right).
    \label{eq:ema_decay}
\end{equation}
Fixed feature-normalization statistics, topology features, and integer
buffers are copied directly. Validation, testing, and saved inference
checkpoints use the EMA states. Checkpoint selection uses validation
balanced accuracy, and test evaluation uses the selected checkpoint.

\section{Additional Results on TUEV}
\label{app:tuev}

We evaluate six-class classification on TUEV.
All metrics are percentages ($\uparrow$); BA and F1 denote balanced
accuracy and macro-F1, respectively, and $\pm$ is the standard deviation
over seeds.
Unlike the main results, which train an adapter end to end
(Section~\ref{sec:method}), every experiment in this appendix, as well as the
representation comparison in Table~\ref{tab:tuev_representations}, is a
frozen-feature probe: each channel's EEG-to-image map is encoded by a
frozen pretrained backbone, and only a classification head
(one hidden layer of 256 units, dropout 0.2) is trained on the
channel-averaged embedding.
The head is early-stopped on validation BA, and the test split is
evaluated once at the selected checkpoint.
These numbers are therefore not directly comparable to
Table~\ref{tab:main_results}.
DINOv3 and V-JEPA~2.1 use five seeds unless stated otherwise; CLIP uses one.
DINOv3 and CLIP use 224-pixel inputs and V-JEPA~2.1 uses 384-pixel inputs,
unless stated otherwise.

\subsection{Backbone and input formulation}
\label{app:tuev_backbones}
With CWT, DINOv3-B averages independently encoded channel features,
whereas V-JEPA~2.1 treats the 16 channels as 16 input frames.
DINOv3-L reduces BA by 6.4 points relative to DINOv3-B.
V-JEPA~2.1-B underperforms DINOv3-B by 8.7 points, while V-JEPA~2.1-L
achieves a similar BA with greater reported uncertainty
(Table~\ref{tab:tuev_backbones}).

\begin{table}[htbp]
    \centering
    \caption{CWT results across backbones on TUEV.
    Bold marks the highest reported value per metric.}
    \label{tab:tuev_backbones}
    \vspace{3pt}
    \small
    \setlength{\tabcolsep}{5pt}
    \begin{tabular}{@{}lrrrrrr@{}}
        \toprule
        Backbone & Params. & Seeds & Acc. & BA & F1 & AUROC \\
        \midrule
        DINOv3-B
        & 86M & 5 & 85.1 & $67.5 \pm 2.2$
        & 65.6 & \textbf{95.9} \\
        DINOv3-L
        & 300M & 5 & 84.4 & $61.1 \pm 3.5$
        & 59.6 & 95.0 \\
        V-JEPA~2.1-B
        & 80M & 5 & 84.6 & $58.8 \pm 1.6$
        & 57.7 & 95.6 \\
        V-JEPA~2.1-L
        & 300M & 5 & 85.0 & $\mathbf{67.6} \pm 4.5$
        & \textbf{66.6} & 95.3 \\
        \bottomrule
    \end{tabular}
\end{table}

\subsection{Role of visual pretraining}
\label{app:tuev_pretraining}
Freezing a randomly initialized DINOv3-B collapses BA to chance
(16.7\%, i.e., one in six classes; Table~\ref{tab:tuev_pretraining}).
Training the same architecture end to end on TUEV, with all 86M parameters
updated, reaches 65.3\% BA on one seed, 2.2 points below the frozen
pretrained encoder with only a classification head.
The frozen encoder's performance therefore comes from the representations
learned during visual pretraining rather than from the ViT architecture
alone.

\begin{table}[htbp]
    \centering
    \caption{Effect of visual pretraining for DINOv3-B with CWT on TUEV.}
    \label{tab:tuev_pretraining}
    \vspace{3pt}
    \small
    \setlength{\tabcolsep}{5pt}
    \begin{tabular}{@{}lrrrrr@{}}
        \toprule
        Encoder & Seeds & Acc. & BA & F1 & AUROC \\
        \midrule
        Frozen, pretrained & 5 & \textbf{85.1} & $\mathbf{67.5} \pm 2.2$ & \textbf{65.6} & \textbf{95.9} \\
        Frozen, random initialization & 5 & 66.8 & $16.7 \pm 0.0$ & 13.3 & 53.7 \\
        Trained end to end from scratch & 1 & 83.7 & 65.3 & 63.7 & 91.7 \\
        \bottomrule
    \end{tabular}
\end{table}

\subsection{Input resolution}
\label{app:tuev_resolution}
CWT and the S-transform remain the two best representations at every
tested resolution (Table~\ref{tab:tuev_resolution}).
At 64 pixels the S-transform slightly exceeds CWT
($68.4 \pm 1.8$ versus $66.9 \pm 3.8$), and neither representation gains
from 512-pixel inputs, including a finer 256-frequency CWT grid or a
log-spaced frequency axis.
For DINOv3-L, 64-pixel inputs give $63.7 \pm 1.0$ BA versus
$61.1 \pm 3.5$ at 224 pixels.
Differences across resolutions are within about one seed standard
deviation, and the 512-pixel settings use one seed.

\begin{table}[htbp]
    \centering
    \caption{Input resolution for DINOv3-B on TUEV. The CWT and
    S-transform use 64 frequencies on a linear axis unless stated otherwise.}
    \label{tab:tuev_resolution}
    \vspace{3pt}
    \small
    \setlength{\tabcolsep}{5pt}
    \begin{tabular}{@{}lrrrrr@{}}
        \toprule
        & & \multicolumn{2}{c}{\textbf{CWT}} & \multicolumn{2}{c}{\textbf{S-transform}} \\
        \cmidrule(lr){3-4} \cmidrule(lr){5-6}
        Input & Seeds & BA & AUROC & BA & AUROC \\
        \midrule
        64 px & 5 & $66.9 \pm 3.8$ & 95.4 & $\mathbf{68.4} \pm 1.8$ & \textbf{95.9} \\
        224 px & 5 & $\mathbf{67.5} \pm 2.2$ & 95.9 & $66.1 \pm 1.9$ & 95.0 \\
        512 px & 1 & 64.2 & \textbf{96.3} & 65.3 & 95.6 \\
        512 px, 256 frequencies & 1 & 67.4 & \textbf{96.3} & 66.0 & 95.6 \\
        512 px, log-spaced frequencies & 1 & 64.5 & 95.9 & 63.0 & 94.9 \\
        \bottomrule
    \end{tabular}
\end{table}

\subsection{Channel arrangement}
\label{app:tuev_layout}
Encoding each channel independently and averaging the embeddings
outperforms every single-image mosaic that lets DINOv3-B attend across
channels in one forward pass, by 2.9 to 6.6 BA points
(Table~\ref{tab:tuev_layout}).
For V-JEPA~2.1-B, treating channels as frames makes BA depend on an
arbitrary channel order: reversing the order raises BA by 5.4 points.
Packing several channels into each frame, or using consecutive time
windows as frames (57.8 for V-JEPA~2.1-B and 57.6 for V-JEPA~2.1-L, one seed
each), does not close this gap.
Both observations suggest that a frozen encoder does not by itself
exploit cross-channel structure through its spatial or temporal
attention, which motivates learning channel fusion in the adapter
(Section~\ref{sec:token_adaptation}).

\begin{table}[htbp]
    \centering
    \caption{Channel arrangement with CWT on TUEV. Mosaics tile the 16
    channel maps into one image of rows $\times$ columns cells
    (224 pixels each); the padded mosaic leaves 16-pixel gaps between
    cells. For V-JEPA~2.1-B, ch./frame is the number of channels tiled into
    each input frame.}
    \label{tab:tuev_layout}
    \vspace{3pt}
    \small
    \setlength{\tabcolsep}{5pt}
    \begin{tabular}{@{}llrrrrr@{}}
        \toprule
        Backbone & Arrangement & Seeds & Acc. & BA & F1 & AUROC \\
        \midrule
        \multirow{7}{*}{DINOv3-B}
        & Per channel, mean-fused & 5 & \textbf{85.1} & $\mathbf{67.5} \pm 2.2$ & \textbf{65.6} & \textbf{95.9} \\
        & Mosaic $4 \times 4$ & 5 & 83.7 & $63.1 \pm 1.2$ & 60.2 & 95.7 \\
        & Mosaic $4 \times 4$, padded & 5 & 81.7 & $64.3 \pm 1.8$ & 61.0 & 95.8 \\
        & Mosaic $2 \times 8$ & 5 & 84.4 & $61.6 \pm 1.9$ & 59.6 & 95.7 \\
        & Mosaic $8 \times 2$ & 5 & 83.6 & $63.6 \pm 0.9$ & 61.1 & 94.9 \\
        & Mosaic $1 \times 16$ & 5 & 83.5 & $60.9 \pm 1.3$ & 57.6 & 94.2 \\
        & Mosaic $16 \times 1$ & 5 & 82.2 & $64.6 \pm 1.2$ & 60.1 & 95.2 \\
        \midrule
        \multirow{6}{*}{V-JEPA~2.1-B}
        & 1 ch./frame (16 frames) & 5 & 84.6 & $58.8 \pm 1.6$ & 57.7 & \textbf{95.6} \\
        & 1 ch./frame, reversed order & 5 & \textbf{87.1} & $\mathbf{64.2} \pm 2.9$ & \textbf{63.5} & 95.1 \\
        & 2 ch./frame (8 frames) & 5 & 82.4 & $56.5 \pm 2.4$ & 57.5 & 95.0 \\
        & 4 ch./frame (4 frames) & 5 & 82.8 & $60.9 \pm 3.0$ & 59.2 & 94.4 \\
        & 8 ch./frame (2 frames) & 5 & 82.0 & $60.7 \pm 1.5$ & 58.0 & 94.4 \\
        \bottomrule
    \end{tabular}
\end{table}

\subsection{Normalization of the time--frequency map}
\label{app:tuev_normalization}
By default, each channel's CWT magnitude is clipped at its own 1st and
99th percentiles before resizing and scaled to $[0, 1]$.
Every alternative lowers BA on the same seed
(Table~\ref{tab:tuev_normalization}):
clipping after resizing by 2.0 points, sharing one clipping range across
the 16 channels of a sample by 4.2, using one dataset-level range
estimated on the training split by 5.5, and clipping the raw EEG amplitude
before the transform by 9.6.
Clipping each channel separately keeps a single high-amplitude artifact
channel from compressing the dynamic range of the others.
Each variant uses one seed, so gaps below the default's seed standard
deviation (2.2) should be read with caution.

\begin{table}[htbp]
    \centering
    \caption{CWT normalization for DINOv3-B on TUEV (seed 0 for all rows).}
    \label{tab:tuev_normalization}
    \vspace{3pt}
    \small
    \setlength{\tabcolsep}{5pt}
    \begin{tabular}{@{}lrrrr@{}}
        \toprule
        Clipping range & Acc. & BA & F1 & AUROC \\
        \midrule
        Per channel, before resizing (default) & 85.9 & \textbf{68.5} & 67.5 & 96.0 \\
        Per channel, after resizing & \textbf{87.6} & 66.5 & \textbf{68.0} & \textbf{96.1} \\
        Per sample, shared across channels & 86.4 & 64.3 & 65.2 & 95.8 \\
        Global, from the training split & 84.6 & 63.0 & 61.0 & 94.9 \\
        Raw EEG amplitude, before the transform & 86.1 & 58.9 & 58.6 & 95.8 \\
        \bottomrule
    \end{tabular}
\end{table}

\stopcontents[appendix]

%% file: main.bbl
\begin{thebibliography}{32}
\providecommand{\natexlab}[1]{#1}
\providecommand{\url}[1]{\texttt{#1}}
\expandafter\ifx\csname urlstyle\endcsname\relax
  \providecommand{\doi}[1]{doi: #1}\else
  \providecommand{\doi}{doi: \begingroup \urlstyle{rm}\Url}\fi

\bibitem[Assran et~al.(2023)Assran, Duval, Misra, Bojanowski, Vincent, Rabbat,
  LeCun, and Ballas]{I-JEPA}
Mahmoud Assran, Quentin Duval, Ishan Misra, Piotr Bojanowski, Pascal Vincent,
  Michael Rabbat, Yann LeCun, and Nicolas Ballas.
\newblock { Self-Supervised Learning from Images with a Joint-Embedding
  Predictive Architecture }.
\newblock In \emph{2023 IEEE/CVF Conference on Computer Vision and Pattern
  Recognition (CVPR)}, pp.\  15619--15629, 2023.

\bibitem[Balestriero \& LeCun(2025)Balestriero and LeCun]{LeJEPA}
Randall Balestriero and Yann LeCun.
\newblock {LeJEPA}: Provable and scalable self-supervised learning without the
  heuristics, 2025.
\newblock URL \url{https://arxiv.org/abs/2511.08544}.

\bibitem[Bardes et~al.(2024)Bardes, Garrido, Ponce, Chen, Rabbat, LeCun,
  Assran, and Ballas]{V-JEPA}
Adrien Bardes, Quentin Garrido, Jean Ponce, Xinlei Chen, Michael Rabbat, Yann
  LeCun, Mido Assran, and Nicolas Ballas.
\newblock Revisiting feature prediction for learning visual representations
  from video.
\newblock \emph{Transactions on Machine Learning Research}, 2024.
\newblock ISSN 2835-8856.
\newblock URL \url{https://openreview.net/forum?id=QaCCuDfBk2}.
\newblock Featured Certification.

\bibitem[Chen et~al.(2025)Chen, Shen, Li, Wang, Sun, and Liu]{VisionTS}
Mouxiang Chen, Lefei Shen, Zhuo Li, Xiaoyun~Joy Wang, Jianling Sun, and
  Chenghao Liu.
\newblock Vision{TS}: Visual masked autoencoders are free-lunch zero-shot time
  series forecasters.
\newblock In \emph{Forty-second International Conference on Machine Learning},
  2025.
\newblock URL \url{https://openreview.net/forum?id=5DSj3MfWrB}.

\bibitem[Chen et~al.(2022)Chen, Zhu, Yang, and Zhang]{chenIJCAI}
Zheng Chen, Lingwei Zhu, Ziwei Yang, and Renyuan Zhang.
\newblock Multi-tier platform for cognizing massive electroencephalogram.
\newblock In \emph{Proc. Int. Joint Conf. Artif. Intell. (IJCAI)}, pp.\
  2464--2470, 2022.

\bibitem[El~Ouahidi et~al.(2025)El~Ouahidi, Lys, Th\"{o}lke, Farrugia,
  Pasdeloup, Gripon, Jerbi, and Lioi]{REVE}
Yassine El~Ouahidi, Jonathan Lys, Philipp Th\"{o}lke, Nicolas Farrugia, Bastien
  Pasdeloup, Vincent Gripon, Karim Jerbi, and Giulia Lioi.
\newblock {REVE}: A foundation model for {EEG} - adapting to any setup with
  large-scale pretraining on 25,000 subjects.
\newblock In D.~Belgrave, C.~Zhang, H.~Lin, R.~Pascanu, P.~Koniusz,
  M.~Ghassemi, and N.~Chen (eds.), \emph{Advances in Neural Information
  Processing Systems}, volume 38, Main Conference, pp.\  22541--22577. Curran
  Associates, Inc., 2025.
\newblock \doi{10.52202/085713-0760}.

\bibitem[Harati et~al.(2015)Harati, Golmohammadi, Lopez, Obeid, and
  Picone]{TUEV}
A.~Harati, M.~Golmohammadi, S.~Lopez, I.~Obeid, and J.~Picone.
\newblock Improved {EEG} event classification using differential energy.
\newblock In \emph{2015 IEEE Signal Processing in Medicine and Biology
  Symposium (SPMB)}, pp.\  1--4, 2015.
\newblock \doi{10.1109/SPMB.2015.7405421}.

\bibitem[He et~al.(2016)He, Zhang, Ren, and Sun]{resnet}
Kaiming He, Xiangyu Zhang, Shaoqing Ren, and Jian Sun.
\newblock Deep residual learning for image recognition.
\newblock In \emph{Proceedings of the IEEE Conference on Computer Vision and
  Pattern Recognition (CVPR)}, pp.\  770--778, June 2016.
\newblock \doi{10.1109/CVPR.2016.90}.
\newblock URL
  \url{https://openaccess.thecvf.com/content_cvpr_2016/html/He_Deep_Residual_Learning_CVPR_2016_paper.html}.

\bibitem[Hojjati et~al.(2025)Hojjati, Li, Hameed, Yazidi, Lind, and
  Khadka]{EEG-VJEPA}
Amir Hojjati, Lu~Li, Ibrahim Hameed, Anis Yazidi, Pedro~G. Lind, and Rabindra
  Khadka.
\newblock From video to {EEG}: Adapting joint embedding predictive architecture
  to uncover visual concepts in brain signal analysis.
\newblock arXiv preprint arXiv:2507.03633, 2025.
\newblock URL \url{https://arxiv.org/abs/2507.03633v1}.

\bibitem[Jiang et~al.(2024)Jiang, Zhao, and Lu]{LaBraM}
Wei-Bang Jiang, Liming Zhao, and Bao-liang Lu.
\newblock Large brain model for learning generic representations with
  tremendous {EEG} data in {BCI}.
\newblock In \emph{International Conference on Learning Representations},
  volume 2024, pp.\  16405--16426, 2024.

\bibitem[Jing et~al.(2023)Jing, Ge, Hong, Fernandes, Lin, Yang, An, Struck,
  Herlopian, Karakis, Halford, Ng, Johnson, Appavu, Sarkis, Osman, Kaplan,
  Dhakar, Jayagopal, Sheikh, Taraschenko, Schmitt, Haider, Kim, Swisher,
  Gaspard, Cervenka, Ruiz, Lee, Tabaeizadeh, Gilmore, Nordstrom, Yoo, Holmes,
  Herman, Williams, Pathmanathan, Nascimento, Fan, Nasiri, Shafi, Cash, Hoch,
  Cole, Rosenthal, Zafar, Sun, and Westover]{SPaRCNet}
Jin Jing, Wendong Ge, Shenda Hong, Marta~Bento Fernandes, Zhen Lin, Chaoqi
  Yang, Sungtae An, Aaron~F. Struck, Aline Herlopian, Ioannis Karakis,
  Jonathan~J. Halford, Marcus~C. Ng, Emily~L. Johnson, Brian~L. Appavu, Rani~A.
  Sarkis, Gamaleldin Osman, Peter~W. Kaplan, Monica~B. Dhakar, Lakshman~Arcot
  Jayagopal, Zubeda Sheikh, Olga Taraschenko, Sarah Schmitt, Hiba~A. Haider,
  Jennifer~A. Kim, Christa~B. Swisher, Nicolas Gaspard, Mackenzie~C. Cervenka,
  Andres A.~Rodriguez Ruiz, Jong~Woo Lee, Mohammad Tabaeizadeh, Emily~J.
  Gilmore, Kristy Nordstrom, Ji~Yeoun Yoo, Manisha~G. Holmes, Susan~T. Herman,
  Jennifer~A. Williams, Jay Pathmanathan, Fábio~A. Nascimento, Ziwei Fan,
  Samaneh Nasiri, Mouhsin~M. Shafi, Sydney~S. Cash, Daniel~B. Hoch, Andrew~J.
  Cole, Eric~S. Rosenthal, Sahar~F. Zafar, Jimeng Sun, and M.~Brandon Westover.
\newblock Development of expert-level classification of seizures and rhythmic
  and periodic patterns during {EEG} interpretation.
\newblock \emph{Neurology}, 100\penalty0 (17):\penalty0 e1750--e1762, 2023.
\newblock \doi{10.1212/WNL.0000000000207127}.
\newblock URL
  \url{https://www.neurology.org/doi/abs/10.1212/WNL.0000000000207127}.

\bibitem[Kostas et~al.(2021)Kostas, Aroca-Ouellette, and Rudzicz]{BENDR}
Demetres Kostas, Stéphane Aroca-Ouellette, and Frank Rudzicz.
\newblock {BENDR}: Using transformers and a contrastive self-supervised
  learning task to learn from massive amounts of {EEG} data.
\newblock \emph{Frontiers in Human Neuroscience}, 15, 2021.

\bibitem[Kotoge et~al.(2025)Kotoge, Chen, Kimura, Matsubara, Yanagisawa,
  Kishima, and Sakurai]{kotoge2025dynamic}
Rikuto Kotoge, Zheng Chen, Tasuku Kimura, Yasuko Matsubara, Takufumi
  Yanagisawa, Haruhiko Kishima, and Yasushi Sakurai.
\newblock {EvoBrain}: Dynamic multi-channel {EEG} graph modeling for
  time-evolving brain network.
\newblock In \emph{Thirty-Ninth Conference on Neural Information Processing
  Systems}, 2025.

\bibitem[Lawhern et~al.(2018)Lawhern, Solon, Waytowich, Gordon, Hung, and
  Lance]{EEGNet}
Vernon~J Lawhern, Amelia~J Solon, Nicholas~R Waytowich, Stephen~M Gordon,
  Chou~P Hung, and Brent~J Lance.
\newblock {EEGNet}: a compact convolutional neural network for {EEG}-based
  brain--computer interfaces.
\newblock \emph{Journal of neural engineering}, 15\penalty0 (5):\penalty0
  056013, 2018.

\bibitem[Li et~al.(2022)Li, Ding, Zhang, and Xiu]{FFCL}
Hongli Li, Man Ding, Ronghua Zhang, and Chunbo Xiu.
\newblock Motor imagery {EEG} classification algorithm based on {CNN-LSTM}
  feature fusion network.
\newblock \emph{Biomedical Signal Processing and Control}, 72:\penalty0 103342,
  2022.
\newblock ISSN 1746-8094.
\newblock \doi{10.1016/j.bspc.2021.103342}.
\newblock URL
  \url{https://www.sciencedirect.com/science/article/pii/S1746809421009393}.

\bibitem[Li et~al.(2026)Li, Ma, Han, Xia, Zhang, Xie, Liu, Li, Gan, Huo,
  et~al.]{EEG-JEPA}
Jinhao Li, Zhiyuan Ma, Xueqiao Han, Zhongye Xia, Xinche Zhang, Shanghong Xie,
  Yixuan Liu, Yongjian Li, Runmin Gan, Tianlin Huo, et~al.
\newblock {EEG-JEPA}: Structured latent prediction for {EEG} foundation models.
\newblock \emph{arXiv preprint arXiv:2608.00114}, 2026.

\bibitem[Ma et~al.(2026)Ma, Wu, Lin, Xing, Liu, Jia, and Feng]{ma2026codebrain}
Jingying Ma, Feng Wu, Qika Lin, Yucheng Xing, Chenyu Liu, Ziyu Jia, and
  Mengling Feng.
\newblock {CodeBrain}: Bridging decoupled tokenizer and multi-scale
  architecture for {EEG} foundation model.
\newblock In \emph{The Fourteenth International Conference on Learning
  Representations}, 2026.

\bibitem[Maes et~al.(2026)Maes, Lidec, Scieur, LeCun, and Balestriero]{LeWM}
Lucas Maes, Quentin~Le Lidec, Damien Scieur, Yann LeCun, and Randall
  Balestriero.
\newblock {LeWorldModel}: Stable end-to-end joint-embedding predictive
  architecture from pixels.
\newblock \emph{arXiv preprint arXiv:2603.19312}, 2026.

\bibitem[Mur-Labadia et~al.(2026)Mur-Labadia, Muckley, Bar, Assran, Sinha,
  Rabbat, LeCun, Ballas, and Bardes]{vjepa21}
Lorenzo Mur-Labadia, Matthew Muckley, Amir Bar, Mido Assran, Koustuv Sinha,
  Mike Rabbat, Yann LeCun, Nicolas Ballas, and Adrien Bardes.
\newblock {V-JEPA} 2.1: Unlocking dense features in video self-supervised
  learning.
\newblock arXiv preprint arXiv:2603.14482, 2026.
\newblock URL \url{https://arxiv.org/abs/2603.14482}.

\bibitem[Obeid \& Picone(2016)Obeid and Picone]{TUAB}
Iyad Obeid and Joseph Picone.
\newblock The {Temple University Hospital} {EEG} data corpus.
\newblock \emph{Frontiers in Neuroscience}, 10, 2016.
\newblock ISSN 1662-453X.
\newblock \doi{10.3389/fnins.2016.00196}.
\newblock URL
  \url{https://www.frontiersin.org/journals/neuroscience/articles/10.3389/fnins.2016.00196}.

\bibitem[Peebles \& Xie(2023)Peebles and Xie]{dit}
William Peebles and Saining Xie.
\newblock Scalable diffusion models with transformers.
\newblock In \emph{Proceedings of the IEEE/CVF International Conference on
  Computer Vision (ICCV)}, pp.\  4195--4205, October 2023.
\newblock URL
  \url{https://openaccess.thecvf.com/content/ICCV2023/html/Peebles_Scalable_Diffusion_Models_with_Transformers_ICCV_2023_paper.html}.

\bibitem[Peh et~al.(2022)Peh, Yao, and Dauwels]{CNN-Transformer}
Wei~Yan Peh, Yuanyuan Yao, and Justin Dauwels.
\newblock Transformer convolutional neural networks for automated artifact
  detection in scalp {EEG}.
\newblock In \emph{2022 44th Annual International Conference of the IEEE
  Engineering in Medicine \& Biology Society (EMBC)}, pp.\  3599--3602, 2022.
\newblock \doi{10.1109/EMBC48229.2022.9871916}.

\bibitem[Pradeepkumar et~al.(2026)Pradeepkumar, Piao, Chen, and
  Sun]{pradeepkumar2026tokenizing}
Jathurshan Pradeepkumar, Xihao Piao, Zheng Chen, and Jimeng Sun.
\newblock Tokenizing single-channel {EEG} with time-frequency motif learning.
\newblock In \emph{The Fourteenth International Conference on Learning
  Representations}, 2026.

\bibitem[Radford et~al.(2021)Radford, Kim, Hallacy, Ramesh, Goh, Agarwal,
  Sastry, Askell, Mishkin, Clark, Krueger, and Sutskever]{CLIP}
Alec Radford, Jong~Wook Kim, Chris Hallacy, Aditya Ramesh, Gabriel Goh,
  Sandhini Agarwal, Girish Sastry, Amanda Askell, Pamela Mishkin, Jack Clark,
  Gretchen Krueger, and Ilya Sutskever.
\newblock Learning transferable visual models from natural language
  supervision.
\newblock In \emph{Proceedings of the 38th International Conference on Machine
  Learning}, pp.\  8748--8763, 2021.

\bibitem[Sim{\'e}oni et~al.(2025)Sim{\'e}oni, Vo, Seitzer, Baldassarre, Oquab,
  Jose, Khalidov, Szafraniec, Yi, Ramamonjisoa, et~al.]{DINOv3}
Oriane Sim{\'e}oni, Huy~V Vo, Maximilian Seitzer, Federico Baldassarre, Maxime
  Oquab, Cijo Jose, Vasil Khalidov, Marc Szafraniec, Seungeun Yi, Micha{\"e}l
  Ramamonjisoa, et~al.
\newblock {DINOv3}.
\newblock \emph{arXiv preprint arXiv:2508.10104}, 2025.

\bibitem[Song et~al.(2021)Song, Jia, Yang, and Xie]{ST-Transformer}
Yonghao Song, Xueyu Jia, Lie Yang, and Longhan Xie.
\newblock Transformer-based spatial-temporal feature learning for {EEG}
  decoding.
\newblock \emph{arXiv preprint arXiv:2106.11170}, 2021.

\bibitem[Song et~al.(2023)Song, Zheng, Liu, and Gao]{EEGConformer}
Yonghao Song, Qingqing Zheng, Bingchuan Liu, and Xiaorong Gao.
\newblock {EEG Conformer}: Convolutional transformer for {EEG} decoding and
  visualization.
\newblock \emph{IEEE Transactions on Neural Systems and Rehabilitation
  Engineering}, 31:\penalty0 710--719, 2023.
\newblock \doi{10.1109/TNSRE.2022.3230250}.

\bibitem[Wang et~al.(2024)Wang, Liu, He, Xu, Ma, and Li]{EEGPT}
Guagnyu Wang, Wenchao Liu, Yuhong He, Cong Xu, Lin Ma, and Haifeng Li.
\newblock {EEGPT}: Pretrained transformer for universal and reliable
  representation of {EEG} signals.
\newblock In A.~Globerson, L.~Mackey, D.~Belgrave, A.~Fan, U.~Paquet,
  J.~Tomczak, and C.~Zhang (eds.), \emph{Advances in Neural Information
  Processing Systems}, volume~37, pp.\  39249--39280. Curran Associates, Inc.,
  2024.
\newblock \doi{10.52202/079017-1239}.

\bibitem[Wang et~al.(2025)Wang, Zhao, Luo, Zhou, Jiang, Li, Li, and
  Pan]{CBraMod}
Jiquan Wang, Sha Zhao, Zhiling Luo, Yangxuan Zhou, Haiteng Jiang, Shijian Li,
  Tao Li, and Gang Pan.
\newblock {CBraMod}: A criss-cross brain foundation model for {EEG} decoding.
\newblock In Y.~Yue, A.~Garg, N.~Peng, F.~Sha, and R.~Yu (eds.),
  \emph{International Conference on Learning Representations}, volume 2025,
  pp.\  75310--75346, 2025.

\bibitem[Wang et~al.(2026)Wang, Chen, Chen, Pradeepkumar, Sun, and
  Shi]{WaveBrain}
Zihang Wang, Zheng Chen, Peng Chen, Jathurshan Pradeepkumar, Jimeng Sun, and
  Youhua Shi.
\newblock An {EEG} foundation model with wavelet-aligned representation for
  non-stationary and multi-scale dynamics learning.
\newblock Available at SSRN 6484864, 2026.

\bibitem[Yang et~al.(2023{\natexlab{a}})Yang, Westover, and Sun]{BIOT}
Chaoqi Yang, M~Brandon Westover, and Jimeng Sun.
\newblock {BIOT}: Biosignal transformer for cross-data learning in the wild.
\newblock In \emph{Thirty-seventh Conference on Neural Information Processing
  Systems}, 2023{\natexlab{a}}.
\newblock URL \url{https://openreview.net/forum?id=c2LZyTyddi}.

\bibitem[Yang et~al.(2023{\natexlab{b}})Yang, Xiao, Westover, and
  Sun]{ContraWR}
Chaoqi Yang, Danica Xiao, M~Brandon Westover, and Jimeng Sun.
\newblock Self-supervised {EEG} representation learning for automatic sleep
  staging.
\newblock \emph{JMIR AI}, 2023{\natexlab{b}}.

\end{thebibliography}
